\documentclass[10pt,twocolumn,letterpaper]{article}
\usepackage[pagenumbers]{cvpr}

\usepackage{soul}
\usepackage{cuted}
\usepackage{multirow}
\usepackage{bm}

\definecolor{color1}{rgb}{0.9,0.65,0.65}
\definecolor{color2}{rgb}{0.95,0.8,0.8}
\definecolor{color3}{rgb}{1.0,0.9,0.9}
\newcommand{\best}[1]{\hspace{-\fboxsep}\colorbox{color1}{\textbf{#1}}\hspace{-\fboxsep}}
\newcommand{\second}[1]{\hspace{-\fboxsep}\colorbox{color2}{\textit{#1}}\hspace{-\fboxsep}}
\newcommand{\third}[1]{\hspace{-\fboxsep}\colorbox{color3}{\textit{#1}}\hspace{-\fboxsep}}

\newcommand{\customparskip}{0.2em}
\renewcommand{\paragraph}[1]{\vspace{\customparskip}\noindent\textbf{#1}}
\newcommand{\method}{WorldLifter\xspace}

\definecolor{cvprblue}{rgb}{0.21,0.49,0.74}
\usepackage[breaklinks,colorlinks,allcolors=cvprblue]{hyperref}

\title{WorldLifter: Photorealistic, Controllable, and Physics-Grounded Scene Generation from a Single Image}

\author{%
  Lifu Wei\textsuperscript{1,*}\quad
  Songhe Wang\textsuperscript{2,*}\quad
  Shixun Huang\textsuperscript{1}\quad
  Siyuan Chen\textsuperscript{1}\quad
  Heng Zhang\textsuperscript{1}\\[2pt]
  Weijia Zeng\textsuperscript{1}\quad
  Caoliwen Wang\textsuperscript{1}\quad
  Yuyang Wang\textsuperscript{3}\quad
  Kwang Moo Yi\textsuperscript{1}\quad
  Chuang Gan\textsuperscript{4}\\[2pt]
  Bo Dong\textsuperscript{5}\quad
  Xiao Cui\textsuperscript{5}\quad
  Chao Liu\textsuperscript{1}\quad
  David J. Miller\textsuperscript{2}\quad
  Peter Yichen Chen\textsuperscript{1}\\[5pt]
  \small\textsuperscript{1}University of British Columbia\quad
  \small\textsuperscript{2}Pennsylvania State University\\[-1pt]
  \small\textsuperscript{3}California Institute of Technology\quad
  \small\textsuperscript{4}University of Massachusetts at Amherst\\[-1pt]
  \small\textsuperscript{5}Zelos Tech\\[2pt]
  \small\textsuperscript{*}Equal contribution.
}

\hypersetup{
  pdftitle={\thetitle},
  pdfauthor={Lifu Wei, Songhe Wang, Shixun Huang, Siyuan Chen, Heng Zhang, Weijia Zeng,
    Caoliwen Wang, Yuyang Wang, Kwang Moo Yi, Chuang Gan, Bo Dong, Xiao Cui, Chao Liu,
    David J. Miller, Peter Yichen Chen}
}

\begin{document}
\maketitle
\begin{strip}
\centering
\includegraphics[width=0.92\linewidth]{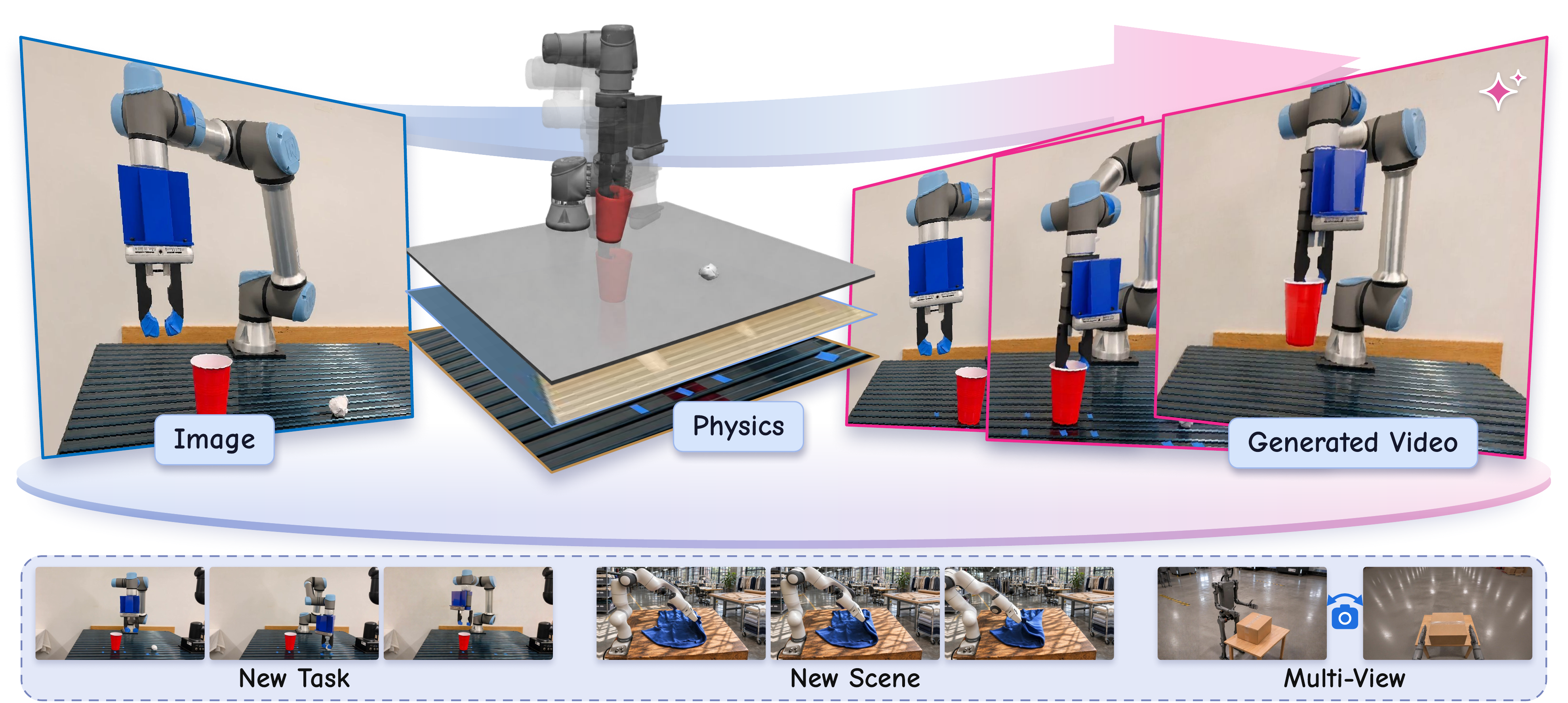}
\captionsetup{hypcap=false}
\captionof{figure}{\method transforms a single RGB image into a simulator-ready environment complete with 3D geometry and physical properties. This grounded scene dynamically and plausibly responds to novel interactions.}
\captionsetup{hypcap=true}
\label{fig:teaser}
\end{strip}

\begin{abstract}
Scaling robot learning requires large amounts of visual experience paired with robot actions, yet collecting such data in the real world is costly and difficult to scale. Physics simulators offer controllable interactions and accurate dynamics, while foundation video models provide powerful priors for photorealistic generation. However, translating simulated interactions into realistic videos remains challenging, as generated appearance can drift from physical states, particularly under object motion, occlusion, and novel viewpoints. We introduce \method, a physics-grounded video generation framework that transforms a single real-world image into diverse, action-controllable robot interaction videos. An agent-driven pipeline reconstructs task-relevant objects for physical simulation, while a foundation video model renders their interactions without requiring a complete 3D scene. By grounding visual appearance in simulated geometry through 3D anchors, entity-centric scene memory, and cross-view attention, \method achieves accurate physical control and consistent visual generation across motion and unseen viewpoints. Experiments show that \method achieves superior physical accuracy and visual consistency over existing video generation methods. More importantly, policies trained from scratch and pretrained agents both benefit from \method-generated experience, achieving improved real-world performance and substantially outperforming conventional simulation and video generation baselines.
\end{abstract}

\section{Introduction}
\label{sec:intro}

Training embodied AI requires massive, diverse visual data paired with robot action trajectories. However, collecting such data with physical robots is slow, costly, and difficult to scale~\cite{droid,openx}. Physics-based simulators provide precise control over robot actions and physically grounded object interactions, making them a major source of virtual training data for robot policies~\cite{chi2023diffusion,graspvla,molmobot,gr00tn1}. Meanwhile, foundation video models have demonstrated remarkable capabilities in synthesizing photorealistic scenes and interactions from minimal visual input~\cite{wan22,veo3,cosmos}. These complementary strengths offer a promising path toward generating realistic robot experience under accurate physical control. The central challenge, however, is how to faithfully translate simulated physical interactions into photorealistic videos that remain consistent with the real scene throughout motion and across viewpoints.

The difficulty lies in maintaining the connection between simulated physical states and the appearance of the real scene. Action-conditioned world models learn to predict the visual consequences of robot actions~\cite{dreamgen,ctrlworld,robotfactored}, but must also learn physical dynamics from data, making accurate interactions difficult to guarantee~\cite{ctrlworld,worldsync}. Simulation-conditioned video generation addresses this issue by using rendered geometry, depth, or motion to guide photorealistic synthesis~\cite{cosmostransfer,roborender,embodiedreamer,realwonder}. However, physically accurate motion does not necessarily translate into visually consistent generation. While these conditions specify how objects move, they do not by themselves preserve the appearance of individual objects as they rotate, become occluded, or reappear from different viewpoints. This problem is particularly challenging when only a single image of the real scene is available, as the model must preserve observed appearance while inferring previously unseen surfaces and camera views. Existing single-image real-to-sim approaches rely primarily on explicit scene representations for visual rendering~\cite{rola,igen,physworld}, limiting their ability to recover the complete visual appearance of the original environment. The remaining challenge is therefore to faithfully render the evolution of a simulated physical world while preserving its connection to the original real-world observation, even under novel interactions and previously unseen viewpoints.

We introduce \method, a physics-grounded video generation framework that establishes this connection from a single RGB image. Rather than requiring a complete reconstruction of the environment, \method lifts the robot and physically interactive scene entities into dedicated physics simulators, where robot actions and object interactions are explicitly determined. A foundation video model built on Wan~\cite{wan22,wan} then generates photorealistic observations of the simulated interactions. To maintain consistency between physical states and visual appearance, we introduce three complementary designs. First, 3D-grounded anchors propagate observed appearance according to the simulated motion of physical surfaces. Second, entity-centric scene memory preserves appearance in the local coordinates of each physical entity, allowing it to persist through motion and occlusion. Third, geometry-guided cross-view attention connects corresponding surfaces across camera views, enabling the generation of previously unobserved viewpoints, including wrist cameras without an initial reference frame. Together with geometry-guided denoising, these designs ground visual generation in the evolving physical scene while allowing the pretrained model to synthesize missing visual content. The resulting framework supports diverse interactions, robot embodiments, and camera configurations without complete 3D scene reconstruction.

We evaluate \method on diverse robot embodiments, manipulation tasks, and physical interactions. Compared with existing generative approaches, \method achieves more accurate control of robot motion and object dynamics while preserving photorealistic appearance, including under novel viewpoints. More importantly, the generated videos provide action-aligned visual observations for robot policy learning. Across three real robotic platforms, policies trained from scratch on \method-generated data transfer directly to the real world without real-world fine-tuning, substantially outperforming policies trained on conventional simulator renderings and existing video generation baselines. Beyond policy training, we show that even powerful pretrained agents can improve their manipulation strategies through experience in \method-generated environments without updating model parameters, achieving more than a 4x speedup in real-world task completion. To summarize, our main contributions are threefold:

\begin{itemize}
    \item We propose \method, a physics-grounded video generation framework that produces photorealistic, physically accurate, and action-controllable videos from a single real-world image, substantially outperforming existing video generation methods.
    \item We demonstrate that \method-generated videos enable training robot policies from scratch without real-world demonstrations, achieving zero-shot transfer to physical robots. We further show that powerful pretrained agents can improve their manipulation strategies through generated experience without updating model parameters.
    \item We provide empirical evidence that visual fidelity is critical for robot policy learning. Despite achieving high success rates in simulation, policies trained on conventional simulator renderings struggle in the real world, whereas training with \method-generated videos substantially improves real-world performance.
\end{itemize}

\section{Related work}
\label{sec:related}

\vspace{-\customparskip}
\paragraph{Real-to-sim reconstruction for robot learning.}
Real-to-sim methods reconstruct physical environments for robot learning. Digital twins typically require multi-view captures and careful scene calibration~\cite{rialto, re3sim, splatsim, phystwin}, while recent approaches reduce reconstruction requirements through articulated scene prediction~\cite{urdformer}, asset retrieval~\cite{acdc}, or object generation~\cite{trellis, gator}. RoLA~\cite{rola} and PhysWorld~\cite{physworld} further enable physical scene construction from minimal visual input. However, these methods rely on explicit scene representations for simulation and rendering, limiting visual fidelity when scene geometry or appearance is incomplete. In contrast, \method reconstructs physically interacting entities while leveraging generative video models for photorealistic rendering.

\paragraph{Physics-grounded video generation.}
Despite their photorealism~\cite{sora, cogvideox, hunyuanvideo, wan22, veo3, cosmos}, video models often struggle with physical consistency~\cite{videophy, phygenbench, kang2025howfar, physicsiq}. Recent methods incorporate physical priors through rigid-body simulation, deformable dynamics, or learned motion models~\cite{physgen, physgaussian, physdreamer, physgen3d, physctrl, wonderplay, neurok}. However, most focus on force-driven object interactions rather than precise robotic control. \method instead uses robot kinematics and simulated object states to govern physical interactions, while grounding generated appearance in the 3D geometry.

\paragraph{Video models for robot simulation.}
Generative augmentation extends existing demonstrations~\cite{roviaug}, while action-conditioned world models predict future observations from language or robot actions~\cite{unipi, unisim, irasim, dreamgen, ctrlworld}. Robot geometry conditioning improves motion control and cross-embodiment generalization~\cite{bridgev2w, robotfactored, xeworld}, but these models still rely on learned dynamics that can fail under unfamiliar interactions~\cite{eva, worldsync}. Simulation-conditioned video renderers instead use explicit physics to guide generation~\cite{cosmostransfer, roborender, embodiedreamer}, but generally assume preconstructed simulation environments. \method extends this paradigm to single-image initialization, maintaining correspondence between simulated physical states and visual appearance across dynamic interactions and previously unseen viewpoints.
\section{Method}
\label{sec:method}
\begin{figure*}[t]
    \centering
    \includegraphics[width=\textwidth]{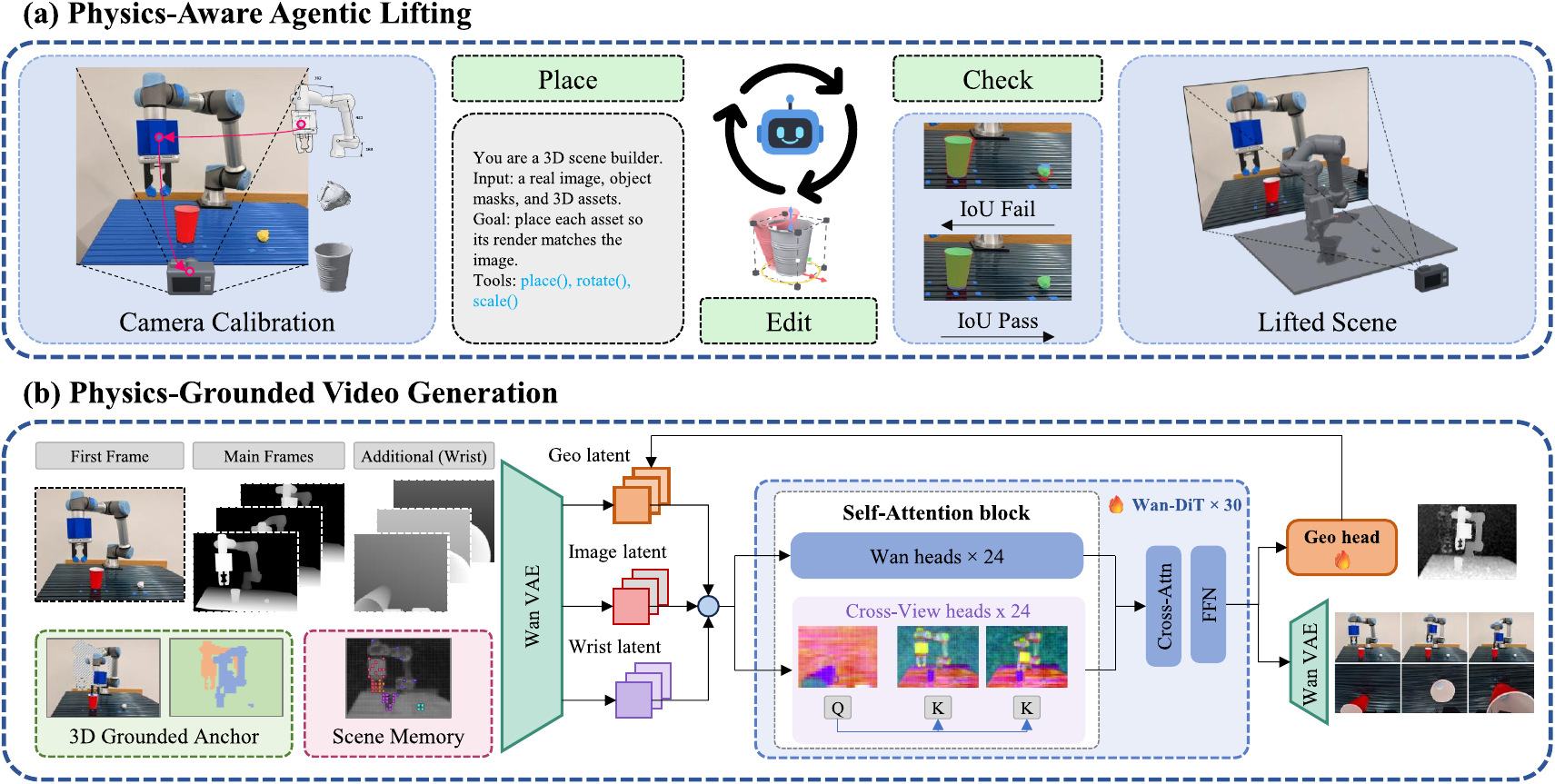}
    \caption{\textbf{Overview of the \method pipeline.} 
    (a) \textbf{Physics-aware agentic lifting:} From a single RGB image, we recover the metric scale using a robot kinematic prior. An agent then selectively extracts and anchors task-relevant objects into optimal physical simulators via closed-loop visual feedback. 
    (b) \textbf{Physics-grounded generative rendering:} Driven by simulated dynamics, a flow-matching video model (based on Wan2.2) synthesizes multi-view rollouts. Appearance is strictly preserved from the source frame via dynamic 3D anchors, entity-centric memory, and cross-view 3D attention.}
    \label{fig:pipeline}
\end{figure*}

Our core idea is to decouple physics from appearance. This avoids the instability of pure generative models while maintaining physical correctness, scene consistency, and high visual quality. As \cref{fig:pipeline} shows, \method has two stages. First, we lift a single image into a physics-ready scene. Second, a video model fine-tuned from Wan2.2~\cite{wan22} uses the input image as a visual anchor and propagates this appearance consistently across all frames to generate the full video.

\paragraph{Problem formulation.}
A standard vision-based robot setup begins with a fixed camera facing the workspace. We adopt this setting but aim for the simplest possible starting point: a single RGB image $I \in \mathbb{R}^{H \times W \times 3}$. We assume the robot's kinematic structure and initial joint angles $\mathbf{q}_0$ are known. However, we require no prior calibration of the source camera, no multi-view captures, and no prior 3D scans.

Given a target sequence of robot joint configurations $\mathbf{q}_{1:T}$, our goal is to synthesize a photorealistic video $V_{1:T}$. In this video, the robot executes the motion and physically interacts with the objects. If the robot has a wrist camera, we also synthesize its video feed, even without an initial image from that wrist view. Since each generated video is aligned with the input robot actions, we can directly train vision-based policies on these rollouts.

In the lifting stage, we turn the input image $I$ into a physics-ready scene $\mathcal{S}$. Executing the robot motion $\mathbf{q}_{1:T}$ in $\mathcal{S}$ yields the object states $\mathbf{s}_{1:T}$. For the original fixed camera $\mathbf{c}$, our video diffusion model $G_\theta$ generates the rollout as:
\begin{equation}
V_{1:T} = G_\theta\big(I,\ \mathcal{R}(\mathbf{q}_{1:T}, \mathbf{c}),\ \mathcal{O}(\mathbf{s}_{1:T}, \mathbf{c})\big),
\label{eq:base_view}
\end{equation}
where $\mathcal{R}$ renders the robot and $\mathcal{O}$ the simulated objects. 

To handle additional viewpoints and camera movements, such as a moving external camera or a wrist camera with trajectory $\mathbf{c}'_{1:T}$, we formulate a second equation. The model naturally extends to generate these novel views by conditioning on the new camera poses:
\begin{equation}
V'_{1:T} = G_\theta\big(I,\ \mathcal{R}(\mathbf{q}_{1:T}, \mathbf{c}'_{1:T}),\ \mathcal{O}(\mathbf{s}_{1:T}, \mathbf{c}'_{1:T})\big).
\label{eq:novel_view}
\end{equation}
In both cases, $G_\theta$ successfully infers the visual content that is occluded or outside the original field of view.

\subsection{Physics-aware agentic lifting}
\label{sec:lifting}

To construct the simulated scene $\mathcal{S}$ (\cref{fig:pipeline}a), we utilize a physics-aware agentic workflow. We first leverage the robot's geometry prior to calibrate the camera and recover the metric scale directly from a single image. Driven by this calibrated scene, an agent then extracts the task-relevant objects and grounds them into the physical simulator.

\paragraph{Robot-prior-based metric calibration.}
Single-image camera calibration is inherently ill-posed, but the robot itself provides a strong geometric prior. Given the robot's known kinematic chain, link meshes, and initial joint angles $\mathbf{q}_0$, we formulate camera calibration as a direct alignment problem. Let $\mathbf{c}=(\mathbf{R},\mathbf{t},f)$ denote the camera pose and focal length in the robot base frame. Fixing $\mathbf{q}_0$, we render the mask $M_\ell(\mathbf{q}_0,\mathbf{c})$ for each link $\ell$ and segment its real counterpart $\hat M_\ell$ in $I$ using SAM~2~\cite{ravi2024sam2}. Since standard mask rendering is non-differentiable, we optimize $\mathbf{c}$ via Powell's method~\cite{powell1964efficient} by minimizing the silhouette discrepancy and keypoint projection error:
\begin{equation}
\begin{aligned}
\mathbf{c}_0=\arg\min_{\mathbf{c}}\;
&\sum_{\ell}\Big(1-\mathrm{IoU}\big(M_\ell(\mathbf{q}_0,\mathbf{c}),\hat M_\ell\big)\Big)\\
&+\lambda\sum_{k}\big\|\pi_{\mathbf{c}}(\mathbf{X}_k)-\hat{\mathbf{u}}_k\big\|^2 ,
\end{aligned}
\label{eq:camera}
\end{equation}
where $\hat{\mathbf{u}}_k$ are 2D keypoints detected in $I$, $\pi_{\mathbf{c}}(\mathbf{X}_k)$ is the image projection of the corresponding 3D keypoint $\mathbf{X}_k$ on the robot, and $\lambda$ balances the two terms.

Unlike traditional hand-eye calibration~\cite{tsai1989new,park1994robot} that requires fiducial markers across multiple poses, or markerless methods dependent on known intrinsics~\cite{lee2020dream,lu2023ctrnet}, our approach recovers extrinsics and focal length from a single uncalibrated image using solely the robot model.

This fitted robot instantly provides the absolute scale for the entire scene. We predict a relative depth map $\hat D$ using MoGe-2~\cite{wang2025moge2} and solve for a global scale factor $s^\ast$ by aligning it with the rendered metric depth $D_{\mathcal{R}}(\mathbf{q}_0,\mathbf{c}_0)$ specifically on the robot pixels $\Omega_{\mathcal{R}}$:
\begin{equation}
s^\ast=\arg\min_{s}\sum_{\mathbf{u}\in\Omega_{\mathcal{R}}}\big(s\,\hat D(\mathbf{u})-D_{\mathcal{R}}(\mathbf{u})\big)^2
\label{eq:depth}
\end{equation}
Multiplying the relative depth by $s^\ast$, we back-project the image using $\mathbf{c}_0$ to construct a metric 3D point cloud in the robot base frame. Finally, we extract the support plane from this point cloud to establish the physical workspace.

\paragraph{Agentic object lifting.}
Unlike recent scene generative models~\cite{sage2026,sceneweaver2025} that generate spatial layouts from scratch, \method strictly aligns its 3D assets to the physical layout of the source image. Because we operate within an already calibrated metric space, our agent is designed not for free-form modeling, but for precise physical grounding and geometric repair. Driven by a multimodal language model (Claude Opus 5.5 from Anthropic), the AI agent uses the source image $I$, the semantic task description, the calibrated camera, and the metric point cloud. It autonomously detects task-relevant elements and keeps the static irrelevant background in the generative prior $G_\theta$. 

For each selected object, the agent extracts 2D masks via SAM~2~\cite{ravi2024sam2}, generates 3D meshes using SAM~3D~\cite{sam3d2025}, and optimizes their spatial poses and scales on the support plane via API calls (\texttt{place()}, \texttt{rotate()}, \texttt{scale()}). Beyond pure geometry, it infers physical properties, sending rigid or articulated bodies to MuJoCo~\cite{todorov2012mujoco} and deformable materials to an IPC solver~\cite{li2020ipc}. 

To guarantee high geometric accuracy, we enforce a closed-loop visual verification step. Each placed object is rendered from $\mathbf{c}_0$ to compute its mask IoU against the original mask in $I$. If the IoU falls below a strict threshold $\gamma$, the agent triggers a self-correction process. Provided with the numerical IoU and a visual overlay of the difference, it identifies the error and makes targeted edits—translating, rotating, rescaling, or generating a new mesh or mask. Edits that lower the IoU are reverted. This refinement loop stops once all objects reach the threshold $\gamma$ or a maximum limit of $K$ edits per object is reached. 
The accepted objects form the physics-ready partial scene $\mathcal{S}$, which then drives the dynamic simulation (Sec.~\ref{sec:video}). Full prompts, tool definitions, and example runs are in the supplementary material.

\subsection{Physics-grounded video generation}
\label{sec:video}

With the scene $\mathcal{S}$ constructed in \cref{sec:lifting}, the simulator provides the continuous 6-DoF trajectory $\mathbf{T}_e(t)$ for every object $e$. 
To render a target view $v$ from either the original camera $\mathbf{c}_0$
or a novel camera $\mathbf{c}'$ (e.g., an unseen wrist camera), we project
a local 3D point $\mathbf{p}$ to pixel coordinates:

\begin{equation}
\mathbf{u}^v_t(\mathbf{p})=\pi_{\mathbf{c}^v_t}\big(\mathbf{T}_e(t)\,\mathbf{p}\big).
\label{eq:surf}
\end{equation}
A point is visible, $\nu^v_t(\mathbf{p})=1$, if its depth aligns with the rendered depth map within a tolerance $\eta$. This explicitly links every pixel across time and viewpoints to both the physics engine and the initial observation $I$.

\paragraph{Multimodal conditioning.}
Our generative backbone $G_\theta$, built upon Wan2.2-5B~\cite{wan22}, uses flow matching~\cite{lipman2023flow}. To inject physical priors, we encode three modalities via the VAE: a rendered geometry sequence $B^v$, a 3D-grounded anchor $A^v$, and the source frame $\bar I^{\,v}$. These are concatenated with the noisy latent $\mathbf{x}^v_\sigma$ along the channel dimension:
\begin{equation}
\mathbf{z}^v=\big[\mathbf{x}^v_\sigma;\,\mathcal{E}(B^v);\,\mathcal{E}(A^v);\,\mathcal{E}(\bar I^{\,v})\big].
\label{eq:concat}
\end{equation}
For novel views lacking an initial observation, $\bar I^{\,v}$ remains strictly blank, forcing the network to rely on the following 3D spatial mechanisms for appearance hallucination.

\paragraph{3D-anchored appearance grounding.}
To propagate the high-fidelity textures of the first frame consistently, we formulate three coupled mechanisms:

\paragraph{Dynamic 3D anchor.}
Using \cref{eq:surf}, we directly warp the visible pixels from $I$ onto their current simulated locations to form the anchor video:
\begin{equation}
A^v_t\big(\mathbf{u}^v_t(\mathbf{p})\big)=\nu_0(\mathbf{p})\,I\big(\mathbf{u}_0(\mathbf{p})\big).
\label{eq:anchor}
\end{equation}
Here, $\mathbf{u}_0(\mathbf{p}) =
\pi_{\mathbf{c}_0}\big(\mathbf{T}_e(0)\,\mathbf{p}\big)$, and
$\nu_0(\mathbf{p})$ indicates whether $\mathbf{p}$ is visible in
the initial observation $I$. Unlike static caches~\cite{ren2025gen3c}, this anchor follows the body dynamics. For tokens well-covered by this anchor, we shortcut the standard noise schedule. Rather than starting from pure noise, known tokens initialize at a customized level $\tau_{\mathrm{k}}<1$:
\begin{equation}
\mathbf{y}_i=(1-\tau_i)\,\mathbf{a}_i+\tau_i\,\boldsymbol{\epsilon}_i,
\label{eq:start}
\end{equation}
where $\mathbf{a}_i$ is the anchor latent and $\tau_i$ switches to $\tau_{\mathrm{k}}$ if the known pixel fraction exceeds a threshold $\rho$. This rigorously constrains the network to refine shading and occlusions rather than regenerating established identities.

\paragraph{Entity-centric scene memory.}
To handle occlusions, we cache first-frame latent patches $\mathbf{f}_{e,j}$ on surface points within the local coordinate frame of each moving entity. Each memory token is defined as:
\begin{equation}
\mathbf{m}_{e,j}=\phi\big(\mathbf{f}_{e,j},\,\nu_{e,j},\,\mathbf{p}_{e,j},\,\mathbf{n}_{e,j},\,e\big),
\label{eq:mem}
\end{equation}
where $\phi$ is a linear embedding. As the entity translates and rotates in SE(3) space, these localized tokens dynamically update the self-attention sequence of the corresponding spatial grid, ensuring temporal consistency upon re-emergence.

\paragraph{Cross-view attention.}
For novel views without initial frames, we establish exact correspondence via 3D raycasting. A query token $i$ in the novel view explicitly attends to a spatial neighborhood $\mathcal{N}_i$ of the source view's keys, collected over the current, initial, and closest visible frames $t^\ast_i$:
\begin{equation}
\mathcal{N}_i=\bigcup_{t'\in\{t,\,0,\,t^\ast_i\}}\mathcal{W}\big(t',\mathbf{g}_{i,t'}\big).
\label{eq:keys}
\end{equation}
This geometrically constructed window $\mathcal{W}$ restricts cross-attention to physically meaningful regions, allowing zero-shot novel view synthesis.

\paragraph{Geometry-guided denoising.}
To ensure physical validity, we decouple the geometry denoising schedule from appearance. The geometry latent $\mathbf{x}^g$ follows a parallel, strictly bounded noise level:
\begin{equation}
\sigma^g_i=\min(\tau^g_i,\;\kappa\sigma),\qquad \kappa<1.
\label{eq:geo}
\end{equation}
For simulated objects, we enforce $\tau^g_i=0$, freezing their geometry to the physics engine output. For the unsimulated background, a larger $\tau^g_i$ permits geometric refinement. 

A dedicated head predicts the geometry velocity $\mathbf{v}^g_\theta$. We optimize the network by jointly minimizing flow matching losses over both appearance and geometry:
\begin{equation}
\mathcal{L} = \mathbb{E}\,\big\|\mathbf{v}_\theta-\mathbf{v}\big\|^2 + \lambda_g\,\mathbb{E}\,\big\|\mathbf{v}^g_\theta-\mathbf{v}^g\big\|^2 .
\label{eq:loss}
\end{equation}
During training, we optimize this objective jointly on exact simulated rollouts and large-scale real-world robot trajectories, using depth from the DROID dataset~\cite{droid}.
\section{Experiments}
\label{sec:experiments}

We evaluate \method{} on video generation quality and zero-shot sim-to-real transfer.
From a single real image and a simulated rollout, we generate videos for the
input camera and novel views, and compare appearance, robot motion, and
physical interactions with ground truth (Sec.~\ref{sec:exp_video}). For
sim-to-real transfer, we evaluate policies
trained or tuned on \method{} videos on three real robots
(Sec.~\ref{sec:sim2real}).

\subsection{Physics-grounded video generation}
\label{sec:exp_video}

We use 791 evaluation clips across 381 scenes, organized into three tracks, all held out at the scene level with no overlap with the training data. The \emph{real robot} and \emph{simulated robot} tracks cover picking, pushing, and drawer manipulation; the real track features DROID, OMX, and UR7e platforms, and the simulated track provides ground-truth multi-view renders. The \emph{physical interaction} track contains box-flap pushing and billiards collisions with ground truth from contact-rich rigid-body simulation. Baselines that could not be run on every clip are scored only on the clips they produced. The \emph{physical interaction} split isolates object dynamics, evaluating box flap articulation from a single photo and billiards collisions against contact-rich rigid-body simulations. For robotic tasks, inference is conditioned strictly on the first frame of the source camera to synthesize either the original perspective (\emph{same view}) or a completely unseen viewpoint (\emph{novel view}).
We evaluate against leading video generation frameworks. Robot video baselines comprise RoboRender, Cosmos-Transfer (depth), Wan2.2-Fun-Control, Ctrl-World, and Wan2.2-TI2V. For physical interactions, we compare against PhysGen3D, PhysCtrl, Force Prompting, WonderPlay, and RealWonder. All baselines use their official weights and native input formats. Visual fidelity is quantified via PSNR, SSIM, and LPIPS against ground-truth sequences. To assess robot control, we measure target pixel error and \emph{Hit} rate (successful gripper contacts). For physical interactions, we measure the accuracy of box lid angles, push directions, ball trajectories, and collision timing.

\begin{figure}[t]
  \centering
  \includegraphics[width=\columnwidth]{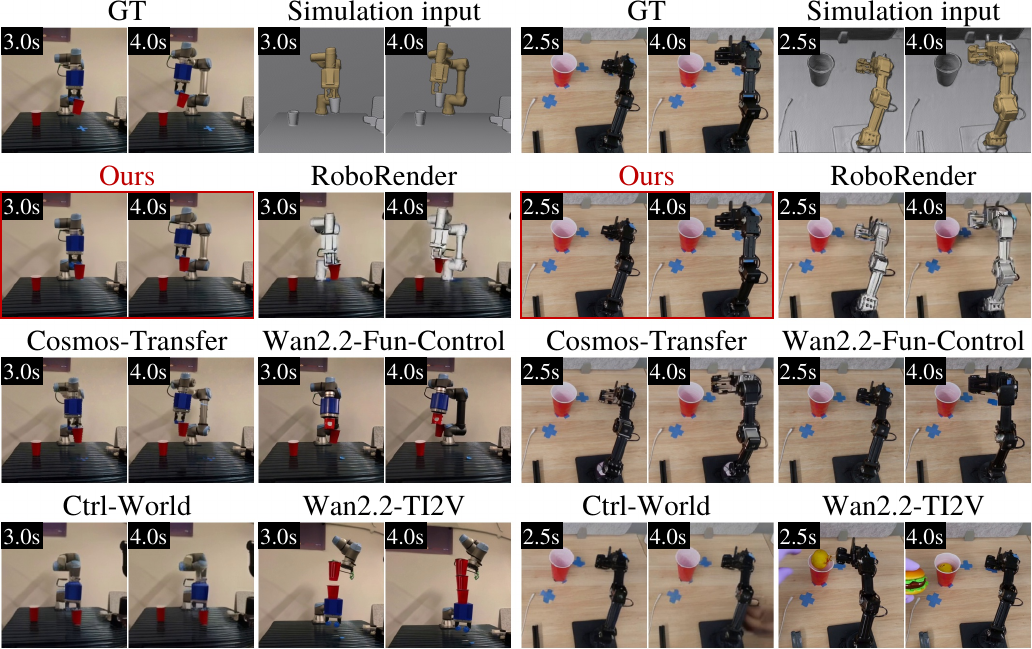}
  \caption{\textbf{Comparison with video baselines.} 
  \method preserves real-world textures while following simulated kinematics.}
  \vspace{-0.5cm}
  \label{fig:compare}
\end{figure}

\paragraph{Results.}
In \cref{tab:robot_video}, \method{} shows a large performance margin across all view protocols. In the constrained novel-view setting, our approach achieves 16.5\,dB PSNR, outperforming the strongest baseline (11.4\,dB) by over 5\,dB. While competing methods often output altered scenes, incorrect robot embodiments, or extreme structural hallucinations in \cref{fig:compare}, \method{} strictly preserves spatial coherence. On same-view clips, it maintains textures and correct robotic structures, yielding an LPIPS of 0.041, whereas baselines like RoboRender and Cosmos-Transfer degrade the robot's appearance. The qualitative results of \method in Fig.~\ref{fig:compare} further demonstrate the generation ability.

Our method also outperforms other methods well on physical interaction tasks (Table~\ref{tab:physics_video}). \method{} raises box-flap angle accuracy from 22.0\% to 95.2\% and is the only method that moves the flap in the correct direction in every clip. On billiards, it improves trajectory accuracy from 34.5\% to 54.2\% and collision-timing accuracy from 46.6\% to 62.7\%. 

\begin{figure*}[t]
  \centering
  \includegraphics[width=\textwidth]{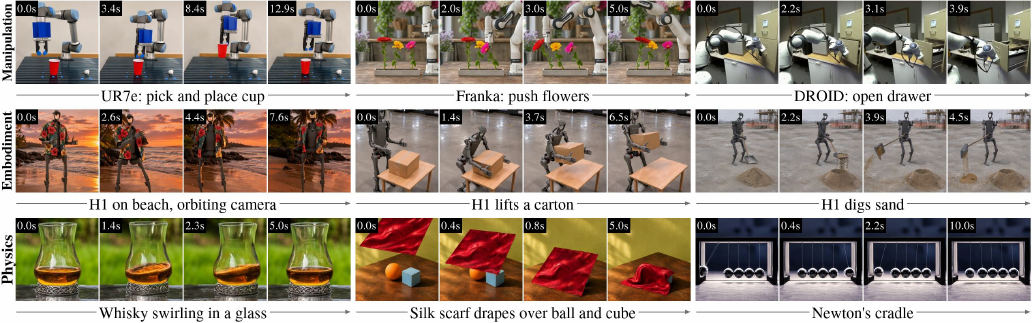}
    \caption{\textbf{Qualitative results.} \method synthesizes photorealistic, physically grounded rollouts. 
    \textbf{Top (manipulation):} Precise contact modeling and rigid-body interactions for varied robotic arms. 
    \textbf{Middle (embodiment):} Complex humanoid dynamics in unconstrained environments, demonstrating novel view synthesis (orbiting camera) and granular physics (sand digging). 
    \textbf{Bottom (physics):} High-fidelity rendering of advanced physical phenomena, validating the framework's compatibility with diverse solvers, including fluid dynamics (swirling liquid), cloth deformation, and multi-body collisions.}
  \label{fig:showcase_wild}
  \vspace{-0.6cm}
\end{figure*}

Beyond the benchmark tasks, \method{} generalizes to a wider range of scenes. Given just a single image and a simulated rollout, it generates realistic videos for multi-joint robot manipulation, humanoid movement under a moving camera, and other physical effects like cloth and sand, as shown in Fig.~\ref{fig:showcase_wild} and the 
\textbf{supplementary material}.

\begin{table}[t]
\small
\caption{\textbf{Quantitative results (real and simulated).} \emph{Same view} reconstructs the input sequence. \emph{Novel view} synthesizes unseen views zero-shot from the initial frame. Metrics: \emph{Hit} (fraction of successful gripper contacts) and \emph{Pos.\ err.} (target pixel deviation).}
\label{tab:robot_video}
\vspace{-1em}
\begin{center}
\renewcommand{\arraystretch}{0.90}
\setlength{\aboverulesep}{0.30ex}
\setlength{\belowrulesep}{0.45ex}
\setlength{\fboxsep}{1pt}
\resizebox{\linewidth}{!}{%
\setlength{\tabcolsep}{3.9pt}%
\begin{tabular}{@{}lccccc@{}}
\toprule
Method & PSNR$\uparrow$ & SSIM$\uparrow$ & LPIPS$\downarrow$ & Hit$\uparrow$ & Pos. err.$\downarrow$ \\
\midrule
\multicolumn{6}{l}{\textit{Same view}} \\
RoboRender & 18.2 & \third{0.778} & \third{0.208} & 0.65 & 7.8 \\
Cosmos-Transfer & 13.5 & 0.512 & 0.495 & \second{0.82} & \second{3.4} \\
Wan2.2-Fun-Control & \second{23.6} & \second{0.886} & \second{0.083} & \third{0.81} & \third{4.1} \\
Ctrl-World & \third{22.1} & 0.764 & 0.273 & 0.50 & 15.7 \\
Wan2.2-TI2V & 15.4 & 0.565 & 0.352 & 0.17 & 43.7 \\
\method{} (Ours) & \best{28.7} & \best{0.928} & \best{0.041} & \best{0.88} & \best{3.2} \\
\midrule
\multicolumn{6}{l}{\textit{Novel view}} \\
RoboRender & \second{11.4} & \second{0.453} & \second{0.561} & \third{0.65} & \third{20.7} \\
Cosmos-Transfer & \third{10.6} & \third{0.367} & 0.651 & \second{0.71} & \second{19.3} \\
Wan2.2-Fun-Control & 9.5 & 0.342 & \third{0.629} & 0.64 & 23.4 \\
Ctrl-World & 7.7 & 0.041 & 0.958 & 0.21 & 42.9 \\
Wan2.2-TI2V & 10.5 & 0.360 & 0.715 & 0.21 & 75.2 \\
\method{} (Ours) & \best{16.5} & \best{0.515} & \best{0.375} & \best{0.76} & \best{16.2} \\
\bottomrule
\end{tabular}}
\end{center}
\vspace{-0.5cm}
\end{table}

\begin{table}[t]
\small
\caption{\textbf{Quantitative evaluation of physical interactions.} Accuracy \% on dynamic rigid-body tasks, encompassing box flap manipulation and billiards cue-ball collisions, measured against a ground-truth contact-rich rigid-body simulation. A clip counts as correct when its lid-angle error is below $10^\circ$, the lid moves in the ground-truth direction, the ball trajectory error is below 15\,cm, or the first collision occurs within 100\,ms of the ground truth, respectively; clips without a detectable collision count as failures.}
\label{tab:physics_video}
\vspace{-1em}
\begin{center}
\renewcommand{\arraystretch}{0.90}
\setlength{\aboverulesep}{0.30ex}
\setlength{\belowrulesep}{0.45ex}
\setlength{\fboxsep}{1pt}
\resizebox{\linewidth}{!}{%
\setlength{\tabcolsep}{4.1pt}%
\begin{tabular}{@{}lcccc@{}}
\toprule
 & \multicolumn{2}{c}{Box flap} & \multicolumn{2}{c}{Billiards} \\ \cmidrule(lr){2-3}\cmidrule(lr){4-5}
Method & Angle acc.$\uparrow$ & Dir. acc.$\uparrow$ & Traj. acc.$\uparrow$ & Coll. acc.$\uparrow$ \\
 & ($<10^\circ$) & & ($<15$\,cm) & ($<100$\,ms) \\
\midrule
PhysGen3D & 13.3 & 52.2 & 8.5 & 6.8 \\
PhysCtrl & 1.0 & \second{99.0} & 7.7 & \third{9.6} \\
Force Prompting & 0.0 & 5.9 & \third{11.8} & 0.0 \\
WonderPlay & \third{21.7} & \third{79.0} & 7.0 & 1.8 \\
RealWonder & \second{22.0} & 65.6 & \second{34.5} & \second{46.6} \\
\midrule
\method (Ours) & \best{95.2} & \best{100.0} & \best{54.2} & \best{62.7} \\
\bottomrule
\end{tabular}}
\end{center}
\vspace{-0.6cm}
\end{table}

\subsection{Zero-shot sim-to-real test}
\label{sec:sim2real}

\begin{figure}[t]
  \centering
  \includegraphics[width=\linewidth]{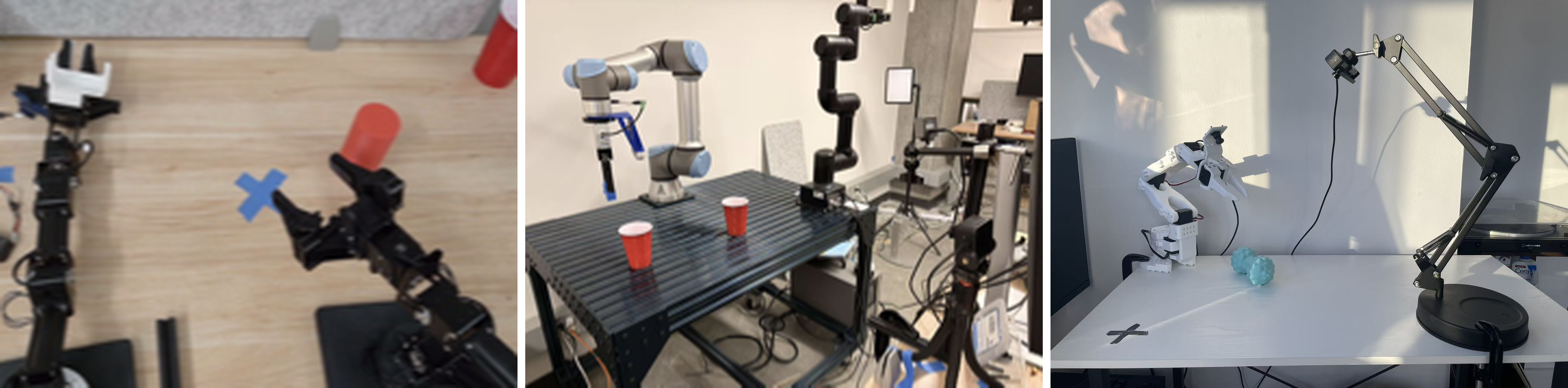}
  \caption{Real-world robotic platforms used for evaluation. From left to right: OMX, UR7e, and SO-101 experimental setups.}
  \label{fig:robot_setup}
\end{figure}

\begin{figure}[t]
  \centering
  \includegraphics[width=\linewidth]{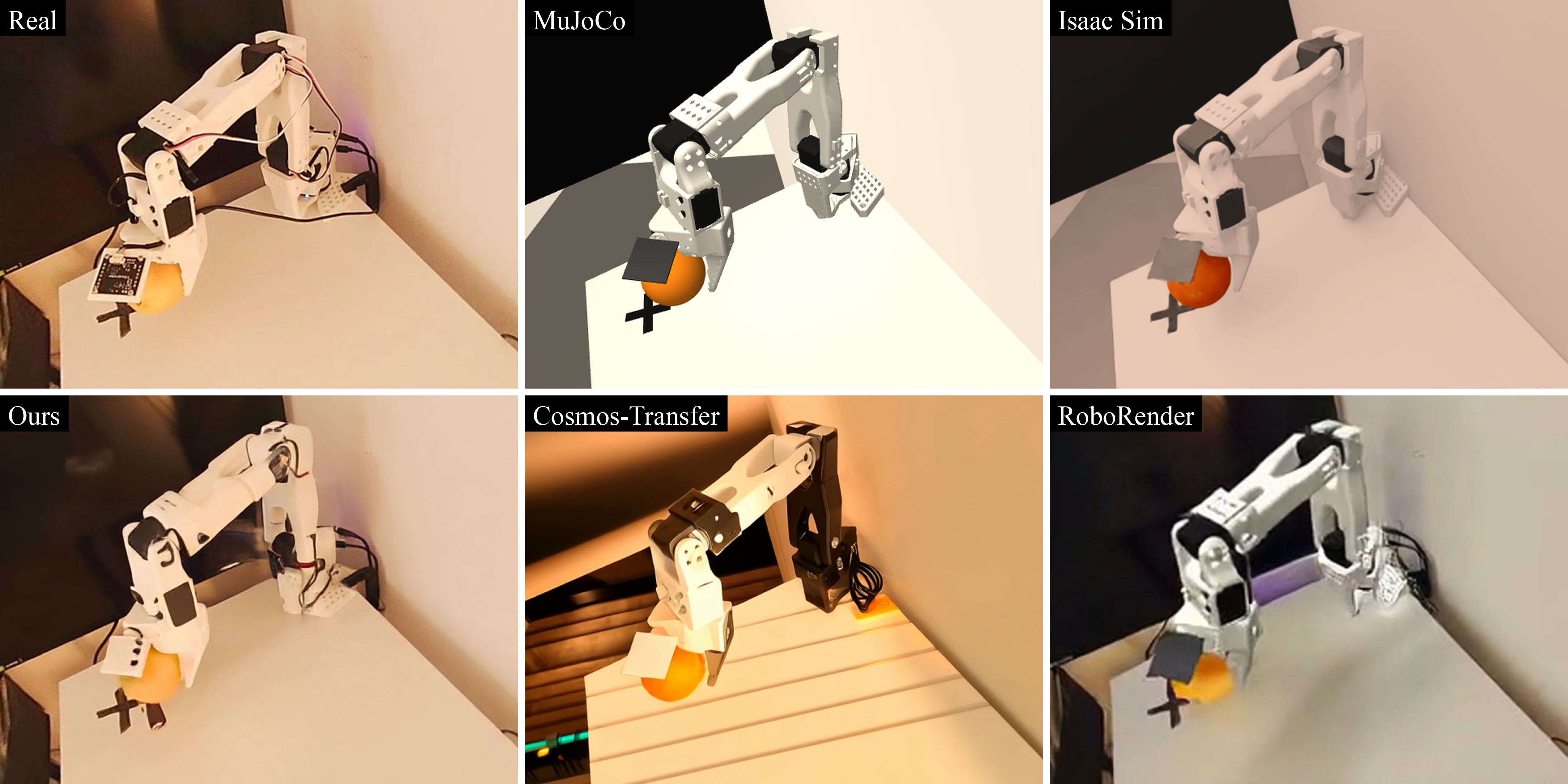}
  \caption{Visual comparison of SO-101 manipulation across real observations, conventional simulators, and video generators.}
  \label{fig:so101_visual_comparison}
  \vspace{-0.5cm}
\end{figure}

\begin{figure}[t]
  \centering
  \includegraphics[width=\linewidth]{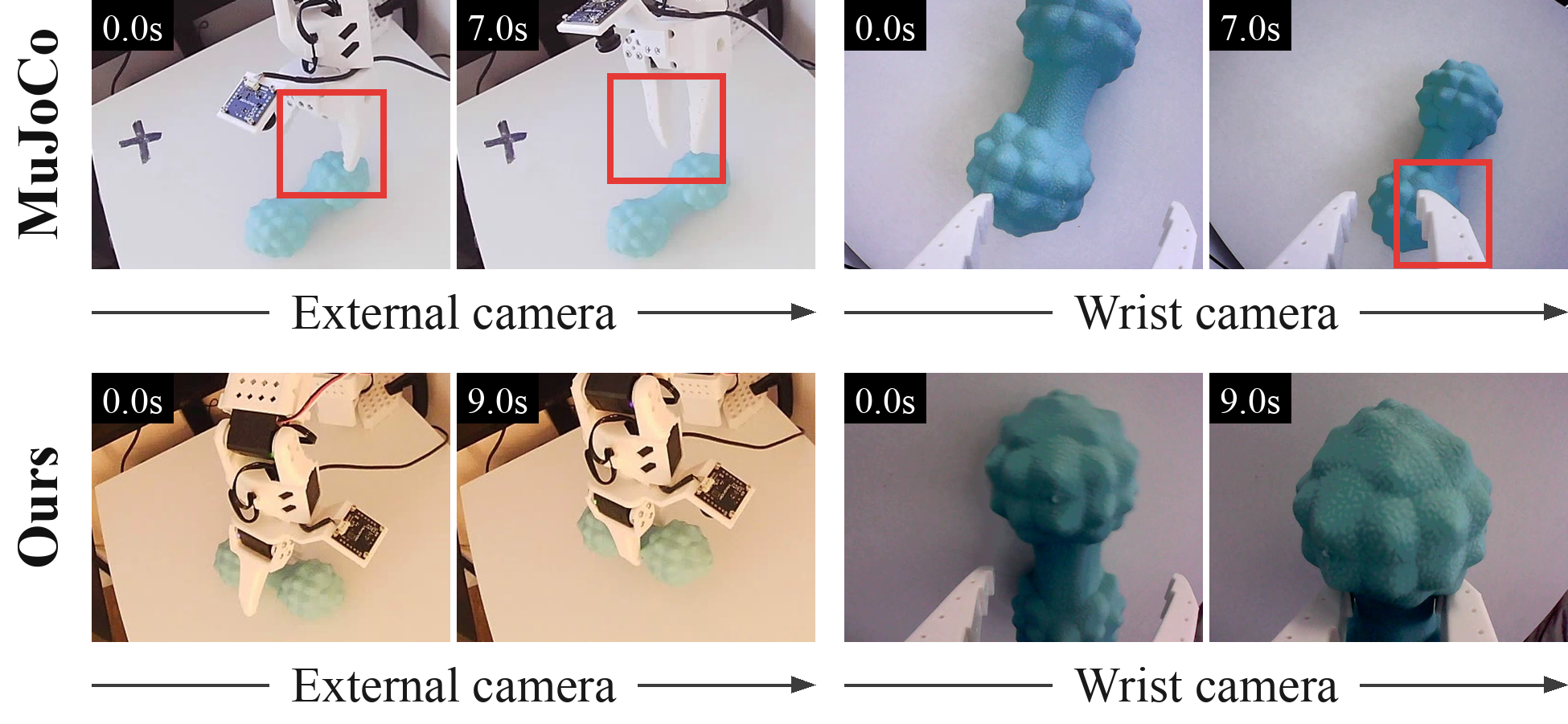}
  \caption{Failure comparison: the MuJoCo-trained policy closes its gripper too early and misses the object, while the WorldLifter-trained policy successfully grasps the object with accurate spatial alignment.}
  \label{fig:failure_comparison}
  \vspace{-0.5cm}
\end{figure}

\begin{table}[t]
\caption{MuJoCo and real-world evaluation results across different robots, tasks, and training data.}
\label{tab:sim2real_results}
\vspace{-1em}
\begin{center}
\renewcommand{\arraystretch}{0.90}
\setlength{\aboverulesep}{0.30ex}
\setlength{\belowrulesep}{0.45ex}
\resizebox{\linewidth}{!}{%
\setlength{\tabcolsep}{7.5pt}%
\begin{tabular}{@{}lllcc@{}}
\toprule
\textbf{Robot} & \textbf{Task} & \textbf{Training Data} &
\textbf{Test MuJoCo} & \textbf{Test Real} \\
\midrule

\multirow{4}{*}{OMX}
& \multirow{2}{*}{Move Cylinder}
& MuJoCo & 43/50 & 0/50 \\
& & WorldLifter & 47/50 & \textbf{31/50} \\
\cmidrule(lr){2-5}
& \multirow{2}{*}{Pick and Drop}
& MuJoCo & 40/50 & 0/50 \\
& & WorldLifter & 42/50 & \textbf{8/50} \\

\midrule
\multirow{2}{*}{UR7e}
& \multirow{2}{*}{Pick up and Stack}
& MuJoCo & 46/50 & 1/50 \\
& & WorldLifter & 49/50 & \textbf{22/50} \\

\midrule
\multirow{10}{*}{SO-101}
& \multirow{5}{*}{Move Cylinder}
& MuJoCo & 49/50 & 9/50 \\
& & Isaac & 37/50 & 6/50 \\
& & Cosmos & 32/50 & 8/50 \\
& & RoboRender & 42/50 & 12/50 \\
& & WorldLifter & 49/50 & \textbf{41/50} \\
\cmidrule(lr){2-5}
& \multirow{5}{*}{Pick and Drop}
& MuJoCo & 50/50 & 0/50 \\
& & Isaac & 40/50 & 2/50 \\
& & Cosmos & 38/50 & 0/50 \\
& & RoboRender & 48/50 & 1/50 \\
& & WorldLifter & 50/50 & \textbf{36/50} \\

\bottomrule
\end{tabular}%
}
\end{center}
\vspace{-0.7cm}
\end{table}

We compare the transfer of policies trained on simulator renderings and on
our videos. We also test how an agent uses visual experience to
refine its manipulation strategy.

\paragraph{Experimental setup.}

We train Diffusion Policy~\cite{chi2023diffusion} across five manipulation settings on three robotic platforms.
One uses conventional simulator renderings, and the
other uses photorealistic observations generated by \method{}. We evaluate the
policies in MuJoCo and deploy them zero-shot on the physical robots. On SO-101,
we also compare with Isaac Sim, Cosmos, and RoboRender. The supplementary
material provides experiments with other vision-language-action (VLA) models
and further implementation and evaluation details.

\paragraph{Visual fidelity.}
In the SO-101 comparison (Fig.~\ref{fig:so101_visual_comparison}), conventional MuJoCo and Isaac Sim renderings reproduce the robot geometry but exhibit substantial differences in lighting, textures, and background appearance compared with real observations. Video generation baselines improve visual realism but introduce other discrepancies. Cosmos-Transfer alters the scene's illumination and spatial appearance, while RoboRender exhibits visible artifacts around the robot and manipulated object. In contrast, \method{} better preserves the appearance and spatial arrangement of the original scene while faithfully rendering the simulated interactions. The resulting videos more closely resemble real observations and maintain greater visual consistency throughout the manipulation sequences, providing more realistic visual experience for robot policy learning.

\paragraph{Policy learning.}
As shown in Table~\ref{tab:sim2real_results}, policies trained on MuJoCo renderings achieve 91.2\% success in simulation (228/250) but only 4.0\% in the real world (10/250) across five robot-task settings, revealing a substantial sim-to-real gap. Isaac Sim similarly shows limited transfer, achieving only 6/50 and 2/50 on the two SO-101 tasks. In contrast, policies trained on \method-generated videos achieve 55.2\% real-world success (138/250), a \ul{\emph{13.8-fold improvement}} over MuJoCo-trained policies, while outperforming all video generation baselines on SO-101. Notably, simulation success improves only modestly (94.8\% vs. 91.2\%), highlighting the importance of visual fidelity for real-world transfer. Figure~\ref{fig:failure_comparison} illustrates this gap: the MuJoCo-trained policy closes its gripper prematurely, suggesting inaccurate perception of object height, whereas the \method-trained policy achieves proper gripper-object alignment and successfully grasps the object.

\begin{figure}[t]
  \centering
  \includegraphics[width=\linewidth]{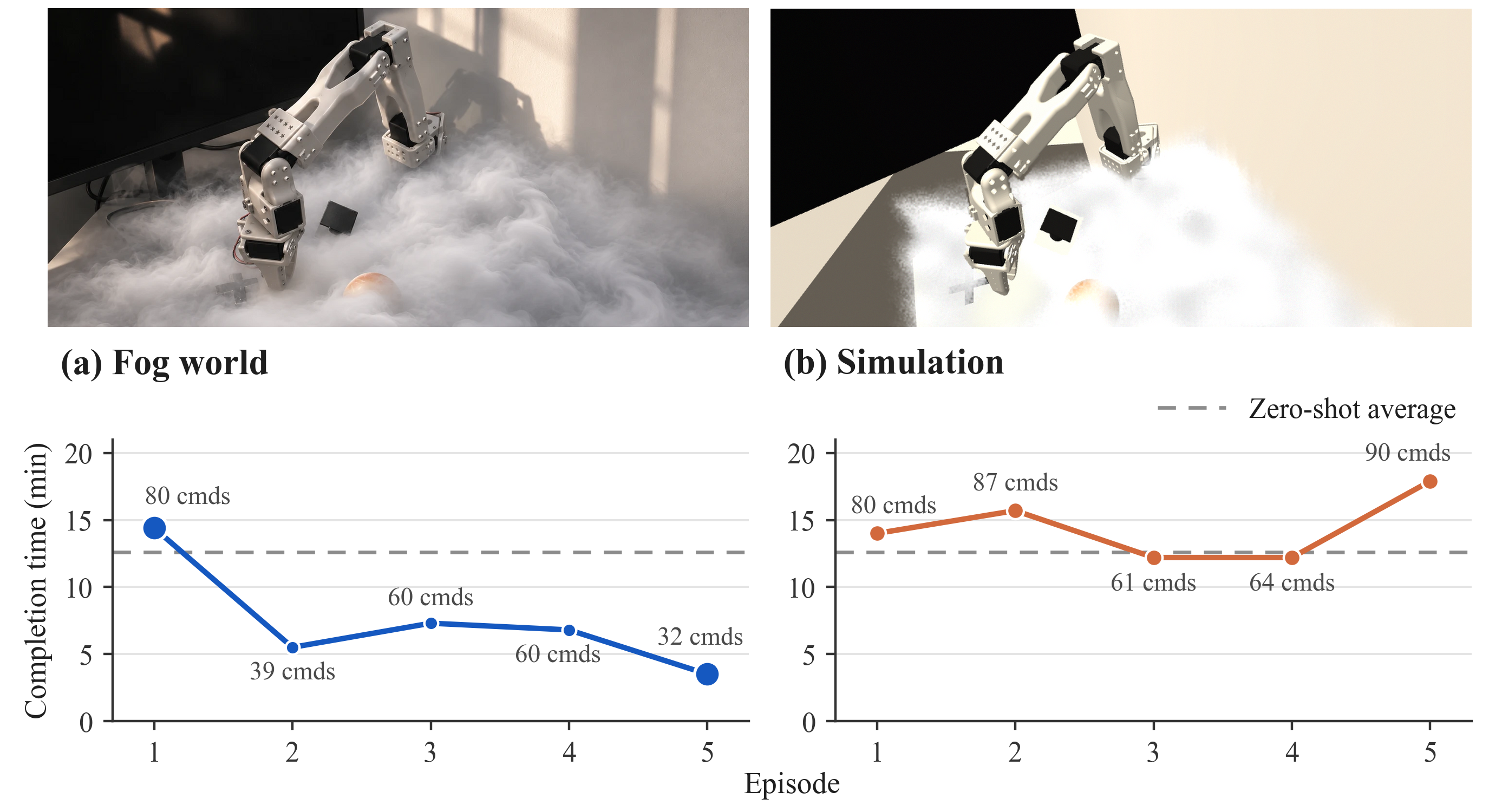}
  \vspace{-0.6cm}
  \caption{\textbf{Agent improvement through visual experience.} Task completion time across five episodes for Fog world (blue) and Simulation (orange). cmds represents the number of commands.}
  \label{fig:agent_learning}
  \vspace{-0.5cm}
  
\end{figure}

\paragraph{Agent improvement through visual experience.}
Beyond conventional policy training, we investigate whether realistic visual experience can improve pretrained agents' manipulation strategies without updating model parameters. We construct a challenging manipulation scenario with dense fog that heavily obscures visual observations (see \cref{supp:agent}), using GPT-6.1 Sol with Agent as Policy (AgP)~\cite{jia2026agentaspolicy} as the control framework. Although the agent can complete the task without prior experience, it requires extensive exploration and repeated adjustments. We then allow the agent to practice in \method-generated videos of the foggy environment. Through repeated interactions, it accumulates experience and summarizes effective strategies into reusable instructions incorporated into its prompt. Notably, the agent discovers a strategy of sweeping away the fog with its robotic arm, revealing the obscured object before manipulation. As shown in Fig.~\ref{fig:agent_learning}, task completion time decreases from approximately 14.5 to 3.5 minutes over five episodes, while executed commands decrease from 80 to 32. The final execution is more than three times faster than the zero-shot average. In contrast, experience in conventional simulation fails to yield comparable real-world improvements, as the simulated fog does not faithfully reproduce real-world visual conditions. These results demonstrate that realistic visual experience enables agents to discover and transfer effective manipulation strategies without updating model parameters, whereas visually inaccurate simulations may not provide the same benefits.

\subsection{Ablation study}
\label{sec:ablation}

To isolate the contribution of our proposed spatial and geometric mechanisms, we perform inference-time ablations on their respective active clips (\cref{tab:ablation}). 

Removing individual components triggers specific physical and perceptual artifacts:
\begin{itemize}[leftmargin=*, parsep=0pt, itemsep=2pt, topsep=2pt]
    \item \textbf{Scene memory:} Its absence causes the most severe perceptual degradation ($+28.9\%$ LPIPS). Objects fail to retain their initial textures after heavy robotic occlusions, leading to identity hallucination upon reappearance.
    \item \textbf{Geometry denoising:} Disabling disentangled denoising forces the model to refine physics and appearance synchronously, which blurs object boundaries and degrades simulated rigid motions.
    \item \textbf{Cross-view attention:} Without 3D-raycasted keys, novel views (e.g., wrist camera) lose structural alignment with the source frame, yielding spatially mismatched textures and a $7.0\%$ PSNR drop.
    \item \textbf{3D anchor:} Removing this shortcut destabilizes visual consistency primarily under large camera movements, as the network struggles to warp first-frame textures stably.
\end{itemize}

\begin{table}[t]
  \small
  \caption{\textbf{Ablation study.} Relative metric degradation when each component is disabled at inference, on relevant active clips only.}
  \label{tab:ablation}
  \vspace{-1em}
  \begin{center}
  \renewcommand{\arraystretch}{0.90}
  \setlength{\aboverulesep}{0.30ex}
  \setlength{\belowrulesep}{0.45ex}
  \setlength{\tabcolsep}{4pt}
  \begin{tabular}{@{}lrr@{}}
    \toprule
    Removed component    & PSNR$\uparrow$ & LPIPS$\downarrow$ \\
    \midrule
    3D anchor            & $-$2.7\%  & $+$12.4\% \\
    Scene memory         & $-$8.5\%  & $+$28.9\% \\
    Cross-view attention & $-$7.0\%  & $+$5.8\%  \\
    Geometry denoising   & $-$6.0\%  & $+$15.7\% \\
    \bottomrule
  \end{tabular}
  \end{center}
  \vspace{-0.5cm}
\end{table}
\section{Conclusion}
\label{sec:conclusion}

We presented \method, which lifts a single image into a 3D scene, simulates it, and renders
main-view and wrist-view videos.
The simulation controls the motion and the first frame controls the appearance.
\method outperforms existing robot and physics video generators. The main limitations are that selective reconstruction cannot recover objects outside the input
image, and that the physics depends on the simulator.
Future work includes reconstructing more of the scene and using more accurate simulators.

{\small
\bibliographystyle{ieeenat_fullname}
\bibliography{main}
}

\clearpage
\maketitlesupplementary

\appendix
\crefname{appendix}{Sec.}{Secs.}\Crefname{appendix}{Section}{Sections}
\crefname{subappendix}{Sec.}{Secs.}\Crefname{subappendix}{Section}{Sections}
\setcounter{figure}{0}\setcounter{table}{0}\setcounter{equation}{0}
\renewcommand{\thefigure}{S\arabic{figure}}\renewcommand{\thetable}{S\arabic{table}}\renewcommand{\theequation}{S\arabic{equation}}
\providecommand{\theHfigure}{}\providecommand{\theHtable}{}\providecommand{\theHequation}{}
\renewcommand{\theHfigure}{S\arabic{figure}}\renewcommand{\theHtable}{S\arabic{table}}\renewcommand{\theHequation}{S\arabic{equation}}
\providecommand{\method}{WorldLifter}
\providecommand{\texorpdfstring}[2]{#1}
\providecommand{\suppcell}[2]{\parbox[t]{#1}{\raggedright\strut #2\strut}}
\renewcommand{\topfraction}{0.9}\renewcommand{\dbltopfraction}{0.9}\renewcommand{\textfraction}{0.07}
\renewcommand{\floatpagefraction}{0.75}\renewcommand{\dblfloatpagefraction}{0.75}
\setcounter{topnumber}{4}\setcounter{dbltopnumber}{3}\setcounter{totalnumber}{6}\renewcommand{\bottomfraction}{0.7}\setcounter{bottomnumber}{2}
\makeatletter
\setlength{\@fptop}{0pt}\setlength{\@fpsep}{12pt}\setlength{\@fpbot}{0pt plus 1fil}
\setlength{\@dblfptop}{0pt}\setlength{\@dblfpsep}{12pt}\setlength{\@dblfpbot}{0pt plus 1fil}
\makeatother

\noindent \cref{supp:recon} describes the physics-aware agentic lifting and evaluates it against ground truth. \cref{supp:sim} lists the simulators. \cref{supp:video} gives the video model and
its training. \cref{supp:setup} defines the benchmark, the metrics and the baseline settings, and \cref{supp:results} adds
breakdowns of \cref{tab:robot_video,tab:physics_video} and the ablation protocol. \cref{supp:policy} covers policy learning and
\cref{supp:agent} agent improvement through visual experience. \cref{supp:limit} discusses limitations, and \cref{supp:qual} collects further qualitative
results.

\section{Physics-Aware Agentic Lifting}
\label{supp:recon}
\subsection{Agent and Tools}
\label{supp:recon:agent}
\begin{figure*}[t]
  \centering
  \includegraphics[width=0.85\linewidth]{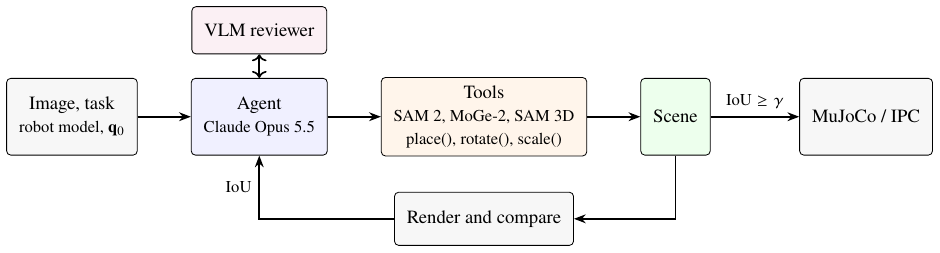}
  \caption{\textbf{Lifting agent.} Objects that stay below IoU $\gamma$ are edited again, at most $K$ times.}
  \label{supp:fig:harness}
\end{figure*}

\begin{figure*}[t]
  \centering
  \includegraphics[width=\linewidth]{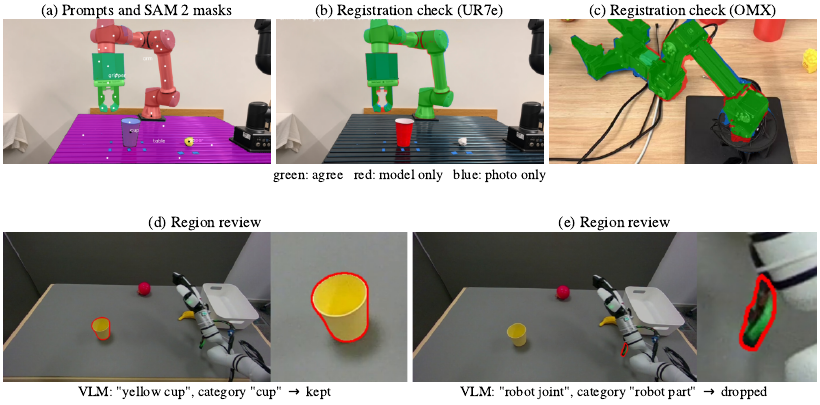}
  \caption{\textbf{What the agent sees.} (a) SAM~2 point / box prompts written by the agent and the resulting masks. (b, c) Robot registration checks. (d, e) Region reviews and the resulting decisions.}
  \label{supp:fig:agent_obs}
\end{figure*}

The lifting agent is a multimodal language model (Claude Opus~5.5) running in a sandboxed shell with one workspace per image.
It follows a short instruction document (\cref{supp:fig:prompt}) and changes the scene only through the
tools in \cref{supp:tab:tools}. Each tool writes its result into a scene state and returns a check image, which the agent looks
at before it decides the next step (\cref{supp:fig:harness,supp:fig:agent_obs}).

\begin{figure*}[t]
  \centering
  \includegraphics[width=\linewidth]{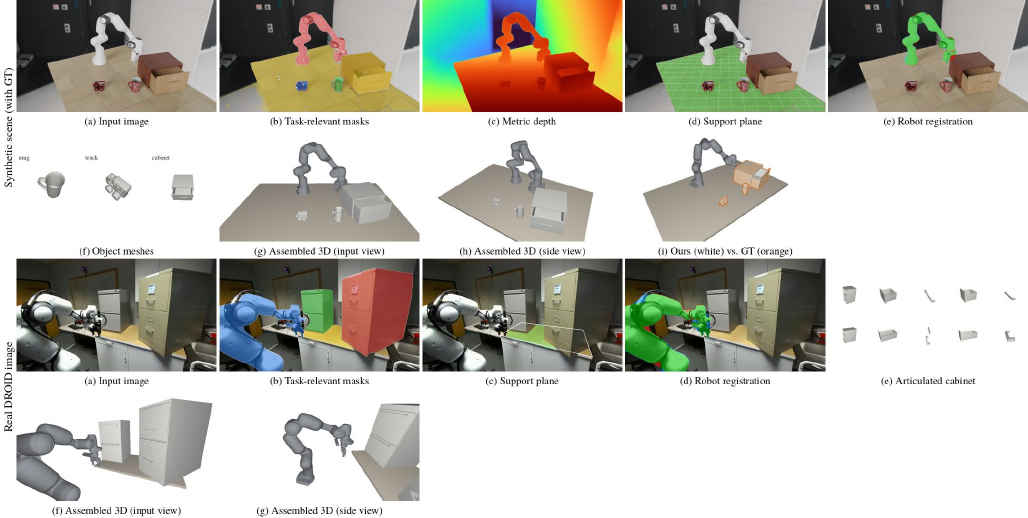}
  \caption{\textbf{Lifting stages.} A synthetic scene with ground truth (top) and a real DROID image (bottom): task-relevant masks,
  metric depth, support plane, robot registration, object meshes (an articulated cabinet for DROID) and the assembled scene.}
  \label{supp:fig:recon_stages}
\end{figure*}

\paragraph{Robot-prior metric calibration.}
The robot links come from the robot model, and its joint angles $\mathbf q_0$ are
known. With $\mathbf q_0$ fixed, \texttt{fit\_robot} renders the
mask of every link, compares it with the SAM~2 mask of that link, and adds the reprojection error of detected keypoints. Powell's
method then optimizes the camera pose and focal length in the robot base frame, starting from several initial poses. MoGe-2 gives
a relative depth map, whose global scale is fitted to the rendered robot depth on the robot pixels. The scaled depth is lifted to
a metric point cloud in the robot frame, and the support plane is fitted to the table pixels with RANSAC. \cref{supp:fig:recon_stages} shows these stages on a synthetic and
a real image.

\paragraph{Task-focused scope.}
From the task text the agent decides what has to be simulated: the robot, the objects named or implied by the task, and the support
plane. For a drawer-opening task, for example, only the cabinet is lifted, as an articulated body. The rest of the scene is not
simulated: it stays in the image, and the video model generates its appearance.

\paragraph{Agentic object lifting.}
For each candidate region, the agent can ask a local vision-language model (Qwen3-VL-8B) for a name, a category and flags
(transparent, deformable). Regions labeled as robot part, shadow, wall or table edge are dropped. A kept object is segmented
with SAM~2, turned into a mesh with SAM~3D, and placed on the support plane through \texttt{place()}, \texttt{rotate()} and
\texttt{scale()} calls; thin, transparent or articulated parts can be replaced by a fitted primitive, with a prismatic or revolute
joint where needed. Rigid and articulated bodies go to MuJoCo and deformable ones to an IPC solver.

\begin{table}[t]
  \centering
  \footnotesize
  \setlength{\tabcolsep}{2pt}
  \begin{tabular}{@{}l l@{}}
    \toprule
    Tool & \suppcell{5.55cm}{What it does and returns} \\
    \midrule
    \texttt{segment}          & \suppcell{5.55cm}{SAM~2 with point / box prompts written by the agent (each robot link, task object, table); overlay} \\
    \texttt{fit\_robot}       & \suppcell{5.55cm}{camera pose and focal length at fixed $\mathbf q_0$ (silhouette + keypoints, Powell); per-link IoU and diff image} \\
    \texttt{depth}            & \suppcell{5.55cm}{MoGe-2 depth, scaled on the robot pixels; metric point cloud} \\
    \texttt{plane}            & \suppcell{5.55cm}{RANSAC support plane on the table pixels} \\
    \texttt{review}           & \suppcell{5.55cm}{VLM label of one outlined region: name, category, flags, proposed action} \\
    \texttt{generate\_object} & \suppcell{5.55cm}{SAM~3D mesh from the masked image (several seeds; small objects on an enlarged crop)} \\
    \texttt{place\_object}    & \suppcell{5.55cm}{\texttt{place()}, \texttt{rotate()}, \texttt{scale()} on the support plane; IoU and diff image} \\
    \texttt{primitive}        & \suppcell{5.55cm}{box / cylinder / handle, or an articulated body fitted to the part masks} \\
    \texttt{background}       & \suppcell{5.55cm}{image-anchored Gaussians for the check renders (not simulated)} \\
    \texttt{settle}           & \suppcell{5.55cm}{short MuJoCo run under gravity; fails if an object drifts by more than 5\,mm} \\
    \bottomrule
  \end{tabular}
  \caption{\textbf{Tool library of the lifting agent.}}
  \label{supp:tab:tools}
\end{table}

\paragraph{Closed-loop verification.}
After every call the scene is rendered from the calibrated camera and compared with the masks. The agent sees the IoU of every object
and a diff image (green: model and photo agree, red: model only, blue: photo only). If an object stays below $\gamma=0.9$, the agent
picks one edit (re-segmentation, new mesh seeds, a new pose fit, a scale-and-position-only fit, a primitive, a mask split, or
dropping a region that is not a task object, such as a shadow) and states why. An edit that lowers the IoU is reverted. Each object gets at most $K=4$ edits. The loop ends when every task-relevant
object passes and the settled scene is stable, or when the budget is used up, in which case the agent reports the object and the
reason.

\paragraph{Example run.}
On a real image of a dexterous hand next to a pot and a cooker (\cref{supp:tab:recon_real}), three edits are worth
noting. The first generated layout is about 15\% too
large (IoU 0.62--0.82), and a new pose fit corrects it. The depth sees through the glass lid, so its mesh comes out flat and is
replaced by a round primitive of fixed height. The table rectangle is biased by the pot in front of it, so its edge direction is
re-estimated from unoccluded pixels only. The final IoUs are 0.987 (pot), 0.911 (cooker) and 0.991 (lid).

\begin{figure*}[t]
  \centering
  \fbox{\begin{minipage}{0.97\linewidth}
  \scriptsize\ttfamily
  You are a 3D scene builder. Input: a real image, the task text, the robot model and its joint angles.
  Goal: build the task-relevant objects so that their render matches the image. Tools: place(), rotate(), scale(), and the tools listed in the tool file.\\[2pt]
  RULES. Act only through the tools. Look at every check image before the next step and report the IoU of every object.
  The robot is known: keep its joint angles fixed and fit only the camera.
  Reconstruct only what the task needs: the robot, the objects named or implied by the task, and the support plane. Everything else stays in the image.
  Do not invent objects or change the layout of the image. Target: IoU >= 0.9 for every task-relevant object, at most 4 edits per object; undo an edit that lowers the IoU.\\[2pt]
  STEPS. (1) segment the robot links, the task objects and the table. (2) fit\_robot. (3) depth, then plane.
  (4) For each object: review -> generate\_object (several seeds) -> place\_object; articulated parts: primitive with a joint.
  (5) If an object fails, choose one edit and say why. (6) Assign rigid / articulated bodies to MuJoCo and deformable ones to IPC.
  (7) settle. (8) Stop when all checks pass, or report the failing object and the reason.
  \end{minipage}}
  \caption{\textbf{Instruction document of the lifting agent.} File paths and environment setup are omitted.}
  \label{supp:fig:prompt}
\end{figure*}

\subsection{Evaluation against Ground Truth}
\label{supp:recon:eval}
\begin{figure*}[t]
  \centering
  \includegraphics[width=\linewidth]{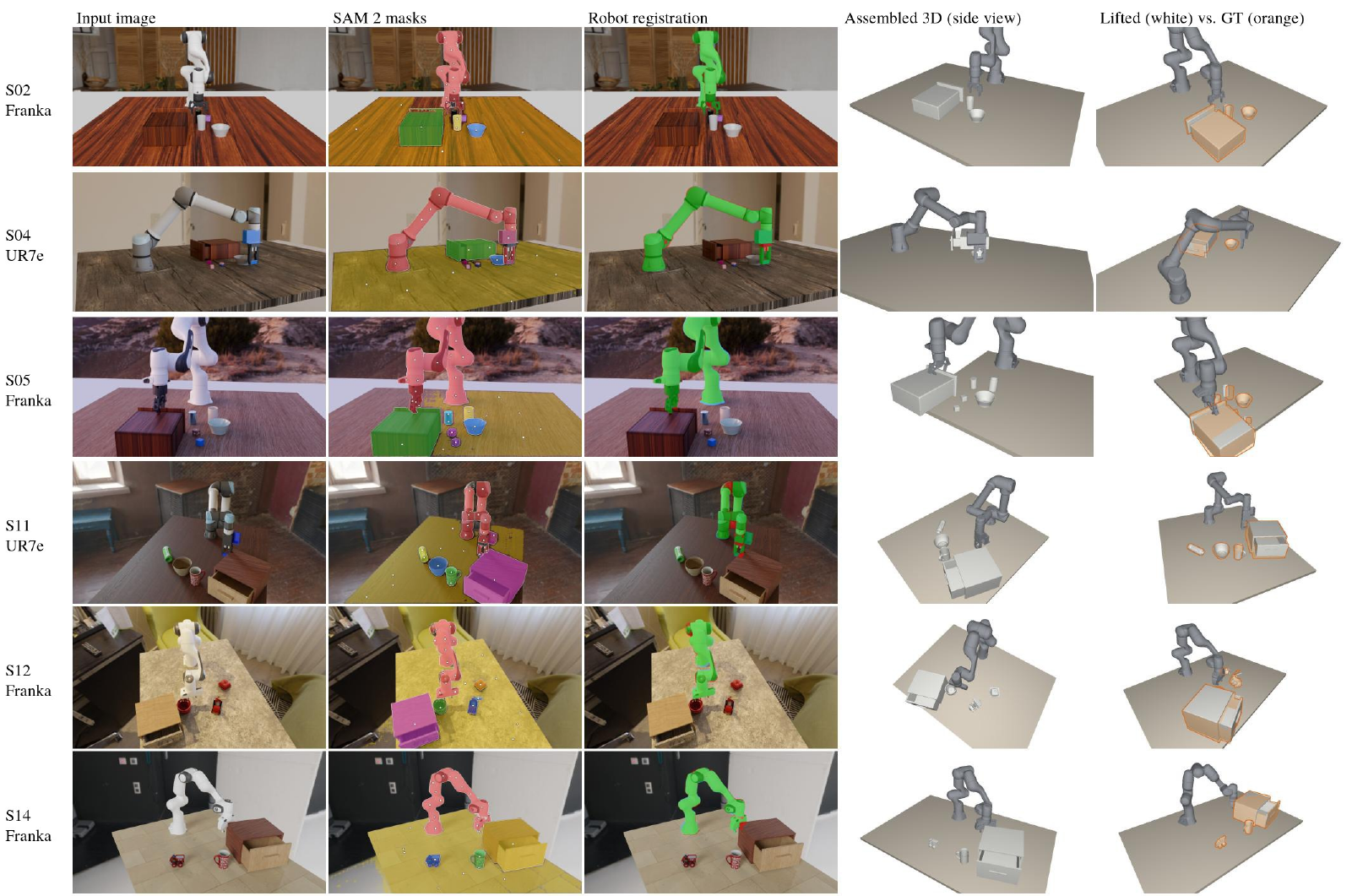}
  \caption{\textbf{Synthetic scenes with ground truth.} Input, masks, robot registration, assembled 3D (side view), and lifted
  geometry (white) vs.\ ground truth (orange) in the robot frame.}
  \label{supp:fig:recon_grid}
\end{figure*}

\begin{figure*}[t]
  \centering
  \includegraphics[width=\linewidth]{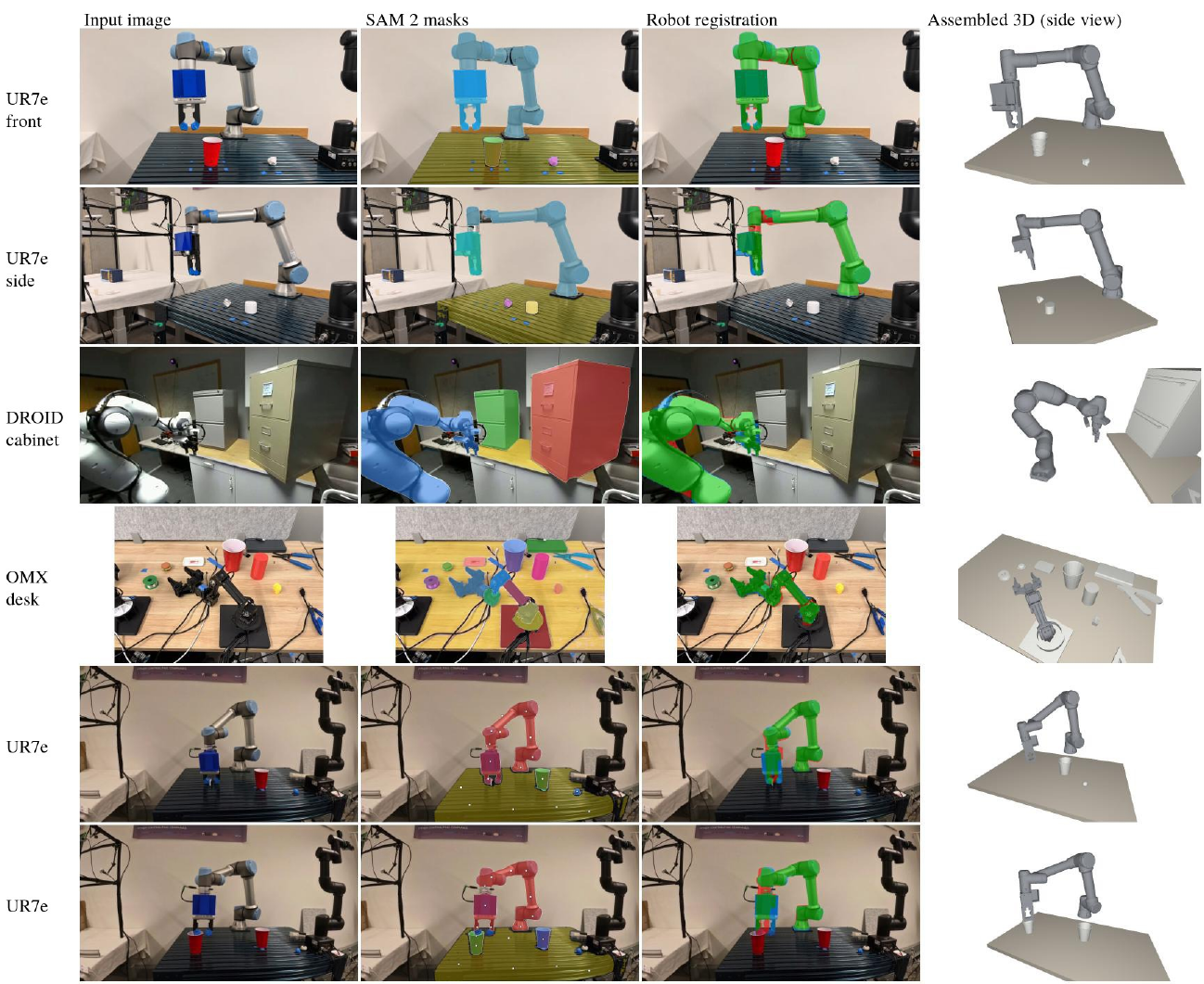}
  \caption{\textbf{Real images.} Input, masks, robot registration, assembled 3D.}
  \label{supp:fig:recon_real}
\end{figure*}

We run the lifting on 14 synthetic scenes with known geometry (\cref{supp:fig:recon_grid}): ten from our simulated tabletop episodes
(UR7e or Franka, front or side camera, six with a drawer cabinet) and four new scenes with scanned objects, open drawers, camera
elevations of 18--52$^\circ$ and focal lengths of 700--1450\,px. Only the image and the joint angles are given.
The mean object position error is 3.2\,cm in the robot frame, the scale error 7.1\%, the Chamfer distance 1.56\,cm and the
F-score@2\,cm 0.75 (\cref{supp:tab:recon_synth}). Without the robot prior (\cref{supp:tab:recon_prior}), the object position error
rises from 3.2 to 51.0\,cm and the camera-center error from 17.9 to 141.4\,cm. The largest errors occur when the object is mostly hidden by the gripper (S08) and for a distant telephoto view (S13). On real images (\cref{supp:tab:recon_real}, \cref{supp:fig:recon_real}), object IoU ranges from 0.906 to 0.991.

\begin{table*}[t]\centering\small\setlength{\tabcolsep}{4pt}
\begin{tabular}{llrrrrrrrrrr}
\toprule
 & & \multicolumn{3}{c}{Camera} & Table & Robot & \multicolumn{5}{c}{Objects}\\
\cmidrule(lr){3-5}\cmidrule(lr){6-6}\cmidrule(lr){7-7}\cmidrule(lr){8-12}
Scene & Robot & $f$ (\%) & $R_c$ ($^\circ$) & $t_c$ (cm) & $h$ (cm) & IoU$_r$ & Pos (cm) & Scale (\%) & CD (cm) & F@2 & IoU$_o$\\
\midrule
S01 & UR7e & 0.5 & 0.63 & 2.4 & 0.9 & 0.970 & 2.1 & 7.3 & 0.67 & 0.95 & 0.964\\
S02 & Franka & 2.6 & 0.72 & 6.2 & 2.6 & 0.976 & 1.7 & 4.6 & 0.83 & 0.91 & 0.941\\
S03 & Franka & 6.2 & 1.07 & 9.0 & 2.7 & 0.981 & 4.6 & 10.0 & 2.01 & 0.59 & 0.951\\
S04 & UR7e & 14.6 & 1.78 & 26.0 & 4.3 & 0.963 & 1.5 & 6.7 & 0.63 & 0.99 & 0.911\\
S05 & Franka & 14.1 & 0.81 & 18.5 & 2.0 & 0.957 & 2.6 & 4.5 & 1.31 & 0.82 & 0.918\\
S06 & UR7e & 0.9 & 2.16 & 5.9 & 6.2 & 0.943 & 2.7 & 9.5 & 1.28 & 0.82 & 0.951\\
S07 & Franka & 10.8 & 0.77 & 16.3 & 3.6 & 0.964 & 4.4 & 6.7 & 2.16 & 0.47 & 0.938\\
S08 & UR7e & 10.6 & 0.58 & 18.6 & 2.6 & 0.957 & 9.8 & 16.7 & 5.66 & 0.10 & 0.790\\
S09 & UR7e & 15.3 & 0.63 & 28.3 & 3.3 & 0.948 & 2.0 & 4.4 & 0.84 & 0.92 & 0.867\\
S10 & Franka & 13.2 & 1.00 & 18.1 & 4.1 & 0.942 & 2.6 & 4.5 & 1.18 & 0.80 & 0.936\\
S11 & UR7e & 8.9 & 0.98 & 14.0 & 7.7 & 0.950 & 3.0 & 4.8 & 1.15 & 0.84 & 0.934\\
S12 & Franka & 11.4 & 2.66 & 13.6 & 8.1 & 0.937 & 1.8 & 6.7 & 0.91 & 0.89 & 0.891\\
S13 & UR7e & 21.7 & 3.36 & 46.0 & 23.7 & 0.886 & 4.8 & 6.1 & 2.41 & 0.48 & 0.907\\
S14 & Franka & 14.1 & 1.68 & 28.5 & 16.8 & 0.946 & 1.7 & 6.4 & 0.85 & 0.94 & 0.941\\
\midrule
Mean &  & 10.4 & 1.34 & 17.9 & 6.3 & 0.951 & 3.2 & 7.1 & 1.56 & 0.75 & 0.917\\
\bottomrule
\end{tabular}
\caption{\textbf{Lifting vs.\ ground truth on 14 synthetic scenes.} $f$: focal error; $R_c$, $t_c$: camera rotation and camera-center
error in the robot frame; $h$: camera-height error over the table; IoU$_r$, IoU$_o$: silhouette IoU of robot and objects; Pos: object
center error in the robot frame; Scale: relative extent error; CD, F@2: Chamfer distance and F-score at 2\,cm in the robot frame.}
\label{supp:tab:recon_synth}
\end{table*}

\begin{table}[t]\centering\footnotesize\setlength{\tabcolsep}{5pt}
\begin{tabular}{@{}lrr@{}}
\toprule
 & Depth only & \method{} \\
\midrule
Focal error (\%) $\downarrow$ & 12.3 & \textbf{10.4} \\
Camera-center error (cm) $\downarrow$ & 141.4 & \textbf{17.9} \\
Camera-height error (cm) $\downarrow$ & 26.0 & \textbf{6.3} \\
Robot IoU $\uparrow$ & 0.539 & \textbf{0.951} \\
Object position error (cm) $\downarrow$ & 51.0 & \textbf{3.2} \\
Object scale error (\%) $\downarrow$ & 33.1 & \textbf{7.1} \\
Object F-score@2\,cm $\uparrow$ & 0.11 & \textbf{0.75} \\
Depth AbsRel $\downarrow$ & 0.386 & \textbf{0.105} \\
\bottomrule
\end{tabular}
\caption{\textbf{Effect of the robot prior on 14 synthetic scenes.} Depth only: MoGe-2 focal and metric depth, robot base placed on
the MoGe-2 table. AbsRel: depth of the assembled scene vs.\ ground-truth depth.}
\label{supp:tab:recon_prior}
\end{table}

\begin{table}[t]
  \centering
  \footnotesize
  \setlength{\tabcolsep}{4pt}
  \begin{tabular}{@{}llc l@{}}
    \toprule
    Case & Robot & Robot IoU & \suppcell{2.6cm}{Object IoU} \\
    \midrule
    DROID cabinet   & Franka + 2F-85 & 0.920 & \suppcell{2.6cm}{cabinet 0.977} \\
    Dexterous pot   & RM75 + XHand   & 0.863 & \suppcell{2.6cm}{pot 0.987, cooker 0.911, lid 0.991} \\
    UR7e, side      & UR7e           & 0.955 & \suppcell{2.6cm}{jar 0.988, paper 0.906} \\
    UR7e, front     & UR7e           & 0.929 & \suppcell{2.6cm}{cup 0.935, paper 0.917} \\
    OMX desk        & OMX            & 0.872 & \suppcell{2.6cm}{6 objects, 0.929--0.987} \\
    \bottomrule
  \end{tabular}
  \caption{\textbf{Silhouette IoU on real images.}}
  \label{supp:tab:recon_real}
\end{table}

\section{Simulation}
\label{supp:sim}
\begin{figure}[t]
  \centering
  \includegraphics[width=\linewidth]{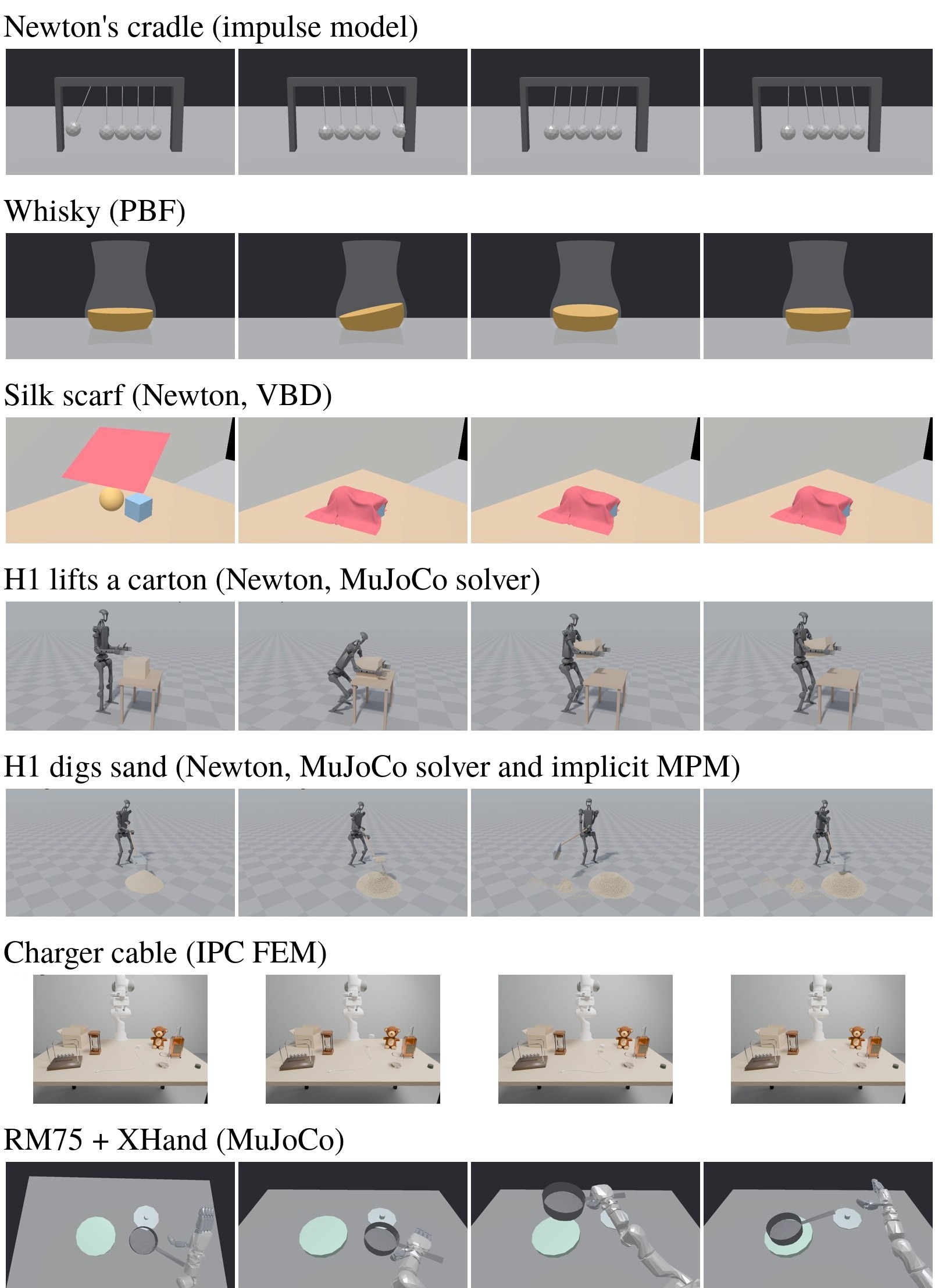}
  \caption{\textbf{Simulation frames.} Simulators as in \cref{supp:tab:sim}.}
  \label{supp:fig:sim}
\end{figure}

The benchmark and policy scenes contain rigid and articulated objects and run in MuJoCo. The showcase
scenes use the solver that fits the material (\cref{supp:tab:sim}, \cref{supp:fig:sim}). In MuJoCo the robot is a multibody in the
same solver as the objects, and each joint follows its target trajectory (recorded joints, a scripted expert or a policy) with a
position servo and gravity compensation. Grasping relies on contact and friction. In the other solvers the robot, or the tool it holds, is a collider that follows the commanded motion. We keep only rollouts
whose penetration stays below 2\,mm in every frame and in which a lifted object stays in the gripper. For a lifted rigid object, mass
is the hull volume times a per-category density, with uniform-density inertia. The arms are a UR7e, an OpenMANIPULATOR-X (OMX), an SO-101, a Franka arm with a
Robotiq 2F-85 or the Franka hand, and a RealMan RM75 with an XHand; the showcases also include a Unitree H1 humanoid and two quadrupeds.

\begin{table}[t]
  \centering
  \footnotesize
  \setlength{\tabcolsep}{4pt}
  \begin{tabular}{@{}ll@{}}
    \toprule
    Scenes (material) & Simulator \\
    \midrule
    Benchmark, policy scenes (rigid, articulated) & MuJoCo \\
    RM75 + XHand, pot to cooker (rigid)  & MuJoCo \\
    Charger cable (deformable)           & IPC FEM \\
    Newton's cradle (rigid impacts)      & impulse model \\
    H1 lifts a carton (humanoid, rigid)  & Newton, MuJoCo solver \\
    H1 digs sand (granular)              & Newton, implicit MPM \\
    Silk scarf (cloth)                   & Newton, VBD \\
    Whisky (liquid)                      & PBF \\
    \bottomrule
  \end{tabular}
  \caption{\textbf{Simulators of the benchmark and showcase scenes.}}
  \label{supp:tab:sim}
\end{table}

\section{Video Model}
\label{supp:video}
\paragraph{Backbone and conditioning.}
The generator is built on Wan2.2-5B (30 DiT blocks, Wan2.2 VAE with $16\times$ spatial and $4\times$ temporal compression) and all
parameters are fine-tuned; the new modules add about 64\,M parameters to the
5.0\,B of the base. Each frame of the geometry video encodes inverse depth, surface normal and depth edges, and the text prompt
enters through umT5 cross-attention. The robot and the camera enter through the rendered geometry and the 3D correspondences used
by the anchor, the memory and the cross-view attention; there is no separate joint or camera embedding.

\paragraph{3D-grounded anchor, entity-centric scene memory and cross-view attention.}
The 3D-grounded anchor and the geometry-guided denoising are implemented as described in the main paper. The entity-centric scene memory stores first-frame
latent patches on the surface of each moving entity in its local frame, together with visibility, local position, normal and entity
index, embeds them with a linear layer and appends them to the self-attention sequence. The tokens move with their entity, so an
occluded object reappears with its first-frame appearance. A second view (\eg, the wrist camera) is placed in the same token
sequence. In the cross-view heads, each query of the second view attends only to the source-view keys around its 3D raycast
correspondence, collected at the current frame, the first frame and the closest frame where the point was visible.

\paragraph{Training and inference.}
Training uses exact simulated rollouts, including moving and wrist cameras, and real robot trajectories from DROID with depth from
the recording (\cref{supp:tab:hparams}). At test time we use
the Euler flow-matching sampler with 20 steps, shift 5 and guidance scale 1, and a single sample with seed 0 for every quantitative
result. Longer videos are generated in 81-frame windows with a one-frame overlap. One window takes a little over a minute on one
H100. Training takes about 150 GPU-hours from the public weights, benchmark inference about 15 GPU-hours for \method{} and about
230 for all baselines together, and policy training about 50 GPU-hours.

\begin{table}[t]
  \centering
  \footnotesize
  \setlength{\tabcolsep}{3pt}
  \begin{tabular}{@{}ll@{}}
    \toprule
    Setting & Value \\
    \midrule
    Resolution            & $1280\times704$ (second view $640\times352$) \\
    Clip length           & 81 frames, 16\,fps (sim.), 15\,fps (real) \\
    Objective             & flow matching, shift 5 \\
    Optimizer             & AdamW, lr $10^{-5}$ (DiT), $10^{-4}$ (new modules) \\
    Batch                 & 1 clip per GPU \\
    Precision / sharding  & bf16 / FSDP \\
    Hardware              & 4 $\times$ H100 80\,GB \\
    \bottomrule
  \end{tabular}
  \caption{\textbf{Training settings.}}
  \label{supp:tab:hparams}
\end{table}

\section{Benchmark, Metrics and Baselines}
\label{supp:setup}
\subsection{Benchmark}
\label{supp:setup:data}
The evaluation has 791 clips from 381 scenes in three tracks (\cref{supp:tab:bench}).
\emph{Real robot.} DROID windows are selected automatically (pick: the gripper closes and rises by at least 4\,cm; push: a
low planar sweep of at least 6\,cm; drawer: a handle pull of at least 6\,cm). The same view is one exterior camera, and the novel views are the other
exterior camera and the wrist camera; views whose calibration fails alignment checks are excluded. UR7e and OMX
windows are new recordings and have only the same-view protocol. Depth comes from the recording (DROID) or
from MoGe-2 scaled to the rendered robot (UR7e, OMX), and the depth-conditioned baselines receive the same depth.
\emph{Simulated robot.} Contact-rich MuJoCo episodes are rendered with Blender. The novel exterior view is a moving camera that
orbits the interaction point, and the novel wrist view a new wrist camera.
\emph{Physical interaction.} Box flap: cardboard, cabinet and toolbox scenes in MuJoCo with a hinge joint; the same push point
receives opposite impulses for opening and closing. Billiards: 59 runs from the NVIDIA PhysicalAI synthetic physical-interaction
dataset with ground truth from its rigid-body simulation, 3--7 balls, four camera types. Each window starts before the first collision.

\begin{table*}[t]\centering\small
\setlength{\tabcolsep}{3.5pt}
\begin{tabular}{lllrrrrrl}
\toprule
Track & Task & Source & Scenes & \multicolumn{4}{c}{Clips} & Clip format \\
\cmidrule(lr){5-8}
 & & & & same & novel ext. & novel wrist & total & \\
\midrule
Real robot
 & Pick        & DROID (Franka)          & 60 & 60 & 58 & 35 & 153 & 4\,s, 15\,fps, $640{\times}360$ \\
 & Push        & DROID                   & 26 & 26 & 17 & 12 & 55  & 4\,s, 15\,fps, $640{\times}360$ \\
 & Drawer open & DROID                   & 27 & 27 & 23 & 12 & 62  & 4\,s, 15\,fps, $640{\times}360$ \\
 & Pick        & UR7e recordings         & 16 & 16 & -- & -- & 16  & 4\,s, 15\,fps, $640{\times}360$ \\
 & Pick        & OMX recordings          & 20 & 20 & -- & -- & 20  & 4\,s, 15\,fps, $640{\times}360$ \\
\midrule
Simulated robot
 & Pick        & Franka / UR7e           & 32 & 32 & 32 & 32 & 96 & 4\,s, 16\,fps, $640{\times}352$ \\
 & Push        & UR7e                    & 24 & 24 & 24 & 24 & 72 & 4\,s, 16\,fps, $640{\times}352$ \\
 & Drawer open & Franka / UR7e           & 24 & 24 & 24 & 24 & 72 & 4\,s, 16\,fps, $640{\times}352$ \\
\midrule
Physical interaction
 & Box flap (open / close) & MuJoCo      & 93 & \multicolumn{3}{c}{93 open + 93 close} & 186 & 2\,s, 30\,fps, $960{\times}540$ \\
 & Billiards   & PhysicalAI dataset      & 59 & \multicolumn{3}{c}{59} & 59 & 2\,s, 30\,fps, $960{\times}540$ \\
\midrule
\multicolumn{3}{l}{Total} & 381 & \multicolumn{3}{c}{} & 791 & \\
\bottomrule
\end{tabular}
\caption{\textbf{Evaluation clips.} 23 DROID novel-view clips have no visible target in the target view and are not scored for
any method.}
\label{supp:tab:bench}
\end{table*}

\subsection{Metrics}
\label{supp:setup:metrics}
Generated frames are matched to the ground-truth (GT) frames by timestamp and resized to the clip resolution; scoring starts after
the conditioning frame. PSNR, SSIM and LPIPS (AlexNet) are computed on full frames and averaged per clip, then over clips.
\emph{Hit}, the fraction of successful gripper contacts, is measured over the contact frames $\mathcal C$ (the annotated
gripper-object contact interval in which the target is visible in the GT). The target (pick and push: the object; drawer: the handle;
OMX: the gripper with the held object) is tracked with SAM~2 in both videos, giving the generated and GT centroids
$\hat{\mathbf c}_t$ and $\mathbf c_t$ and the GT box diagonal $d_t$. Hit is the fraction of frames in $\mathcal C$ where
$\hat{\mathbf c}_t$ is found and $\lVert \hat{\mathbf c}_t - \mathbf c_t\rVert_2 \le \max(0.25\,d_t, 3\,\mathrm{px})$.
\emph{Pos.\ err.} is the mean $\lVert \hat{\mathbf c}_t - \mathbf c_t\rVert_2$ in pixels over frames where the object is found.
\emph{Box flap.} The lid mask is tracked, and the lid angle is the hinge rotation whose projection best matches the mask, smoothed
over time. A clip is correct if the mean angle error is below $10^\circ$; the direction is correct if the lid moves by at least
$5^\circ$ in the GT direction.
\emph{Billiards.} All balls are tracked and lifted to the ball-center plane. The trajectory error is the mean metric distance to
the GT centers, and the first collision is the onset of sustained motion of a ball at rest. The trajectory is correct below 15\,cm,
and the collision timing within 100\,ms of the GT; a clip without a detected collision counts as a failure. On the GT videos themselves, the box-flap angle error is
1.8$^\circ$ / 4.6$^\circ$ (open / close), and the billiards errors are 1.3\,cm and 20\,ms.

\subsection{Baselines}
\label{supp:setup:baselines}
All baselines run with their released weights and native input formats (\cref{supp:tab:baselines}). In the same-view protocol every
method receives the same first frame. In the novel-view protocols each baseline gets its closest available input (target-view
depth, an empty target slot, or a text description of the view). On the physical-interaction track, \method{} simulates the given impulse
in its own lifted scene and renders the rollout, and each baseline receives the same impulse through its own control input; where a method needs object masks,
meshes or a camera, we give it the GT ones. PhysGen3D$^*$ is PhysGen3D with a pose-registration fallback for the clips where its
released registration fails; it is the PhysGen3D row of \cref{tab:physics_video}. A clip that a baseline did not produce is left out
of its mean; \cref{supp:tab:robot_common,supp:tab:phys_common} repeat the comparison on the clips that every method produced.

\begin{table*}[t]\centering\footnotesize
\setlength{\tabcolsep}{3pt}
\begin{tabular}{@{}l l l l l r@{}}
\toprule
Method & \suppcell{3.3cm}{Model} & \suppcell{3.0cm}{Same view} & \suppcell{3.4cm}{Novel view} & Output & Clips \\
\midrule
RoboRender & \suppcell{3.3cm}{Wan2.1-Fun-1.3B-Control + LoRA} & \suppcell{3.0cm}{first frame + depth + robot mask} & \suppcell{3.4cm}{target depth + robot mask} & $416{\times}240$, 15\,fps & 546/546 \\
Cosmos-Transfer & \suppcell{3.3cm}{Cosmos-Transfer1-7B (depth)} & \suppcell{3.0cm}{first frame + depth} & \suppcell{3.4cm}{target depth} & $1280{\times}704$, 24\,fps & 336/546 \\
Wan2.2-Fun-Control & \suppcell{3.3cm}{Wan2.2-Fun-5B-Control} & \suppcell{3.0cm}{first frame + depth} & \suppcell{3.4cm}{target depth} & $1280{\times}704$, 24\,fps & 477/546 \\
Ctrl-World & \suppcell{3.3cm}{released model (SVD)} & \suppcell{3.0cm}{first frames + actions} & \suppcell{3.4cm}{first frame + empty target slots + actions} & $320{\times}192$, 5\,fps & 546/546 \\
Wan2.2-TI2V & \suppcell{3.3cm}{Wan2.2-TI2V-5B} & \suppcell{3.0cm}{first frame + text} & \suppcell{3.4cm}{first frame + text with the target view} & $1280{\times}704$, 24\,fps & 358/546 \\
\midrule
 & & \multicolumn{2}{l}{Physics input (box flap / billiards)} & & \\
\cmidrule(lr){3-4}
PhysGen3D$^*$ & \suppcell{3.3cm}{released pipeline + registration fallback} & \multicolumn{2}{l}{initial velocity of lid / cue ball} & $960{\times}540$, 25\,fps & 149/245 \\
PhysCtrl & \suppcell{3.3cm}{PhysCtrl + CogVideoX-5B} & \multicolumn{2}{l}{drag force at the push point} & $720{\times}404$, 24\,fps & 154/245 \\
Force Prompting & \suppcell{3.3cm}{CogVideoX-5B-I2V point-force model} & \multicolumn{2}{l}{poke point, direction and magnitude} & $720{\times}480$, 24\,fps & 153/245 \\
WonderPlay & \suppcell{3.3cm}{released model (CogVideoX-5B)} & \multicolumn{2}{l}{impulse as a short force pulse} & $960{\times}540$, 24\,fps & 200/245 \\
RealWonder & \suppcell{3.3cm}{released model} & \multicolumn{2}{l}{point impulse / initial velocity} & $832{\times}468$, 33\,fps & 244/245 \\
\bottomrule
\end{tabular}
\caption{\textbf{Baseline settings.} Clips: number produced, out of 546 robot or 245 physical-interaction clips.}
\label{supp:tab:baselines}
\end{table*}

\section{Additional Results}
\label{supp:results}
\paragraph{Robot video generation.}
\cref{supp:tab:robot_groups} splits \cref{tab:robot_video} into real and simulated clips; \method{} is best on PSNR, LPIPS and Hit
in both groups. On the clips that every method produced (\cref{supp:tab:robot_common}), \method{} stays best on every metric. \method{} produces all 546 robot clips and all 245 physical-interaction clips.

\begin{table*}[t]\centering\small
\setlength{\tabcolsep}{4pt}
\begin{tabular}{lcccccccccccc}
\toprule
 & \multicolumn{3}{c}{Real, same view} & \multicolumn{3}{c}{Real, novel view} & \multicolumn{3}{c}{Sim, same view} & \multicolumn{3}{c}{Sim, novel view} \\
\cmidrule(lr){2-4} \cmidrule(lr){5-7} \cmidrule(lr){8-10} \cmidrule(lr){11-13}
Method & PSNR$\uparrow$ & LPIPS$\downarrow$ & Hit$\uparrow$ & PSNR$\uparrow$ & LPIPS$\downarrow$ & Hit$\uparrow$ & PSNR$\uparrow$ & LPIPS$\downarrow$ & Hit$\uparrow$ & PSNR$\uparrow$ & LPIPS$\downarrow$ & Hit$\uparrow$ \\
\midrule
RoboRender & 17.3 & 0.208 & 0.72 & 10.9 & 0.513 & 0.61 & 19.9 & 0.209 & 0.52 & 11.9 & 0.603 & 0.69 \\
Cosmos-Transfer & 12.8 & 0.472 & 0.84 & 9.5 & 0.651 & 0.64 & 14.4 & 0.528 & 0.80 & 11.1 & 0.651 & 0.74 \\
Wan2.2-Fun-Control & 23.2 & 0.089 & 0.86 & 9.1 & 0.685 & 0.61 & 24.2 & 0.073 & 0.73 & 9.8 & 0.593 & 0.66 \\
Ctrl-World & 22.8 & 0.249 & 0.62 & 6.7 & 0.950 & 0.23 & 20.7 & 0.317 & 0.29 & 8.5 & 0.965 & 0.19 \\
Wan2.2-TI2V & 14.3 & 0.371 & 0.15 & 9.0 & 0.734 & 0.25 & 17.1 & 0.323 & 0.21 & 11.2 & 0.707 & 0.19 \\
\midrule
\method{} & \textbf{27.3} & \textbf{0.045} & \textbf{0.91} & \textbf{12.6} & \textbf{0.443} & \textbf{0.70} & \textbf{31.4} & \textbf{0.034} & \textbf{0.83} & \textbf{19.8} & \textbf{0.318} & \textbf{0.80} \\
\bottomrule
\end{tabular}
\caption{\textbf{\Cref{tab:robot_video}, split into real and simulated clips.} Real: DROID, UR7e and OMX (novel views: DROID only).}
\label{supp:tab:robot_groups}
\end{table*}

\begin{table}[t]\centering\footnotesize
\setlength{\tabcolsep}{2.5pt}
\begin{tabular}{lcccccc}
\toprule
 & \multicolumn{3}{c}{Same view} & \multicolumn{3}{c}{Novel view} \\
\cmidrule(lr){2-4} \cmidrule(lr){5-7}
Method & PSNR$\uparrow$ & LPIPS$\downarrow$ & Hit$\uparrow$ & PSNR$\uparrow$ & LPIPS$\downarrow$ & Hit$\uparrow$ \\
\midrule
RoboRender & 18.4 & 0.207 & 0.68 & 11.6 & 0.568 & 0.68 \\
Cosmos-Transfer & 13.5 & 0.494 & 0.83 & 10.6 & 0.651 & 0.70 \\
Wan2.2-Fun-Control & 23.7 & 0.081 & 0.85 & 9.5 & 0.623 & 0.69 \\
Ctrl-World & 21.9 & 0.279 & 0.48 & 7.7 & 0.963 & 0.19 \\
Wan2.2-TI2V & 15.5 & 0.347 & 0.18 & 10.6 & 0.710 & 0.17 \\
\midrule
\method{} & \textbf{29.2} & \textbf{0.041} & \textbf{0.90} & \textbf{17.5} & \textbf{0.354} & \textbf{0.78} \\
\midrule
$n$ (clips) & \multicolumn{3}{c}{153} & \multicolumn{3}{c}{161 (Hit: 158)} \\
\bottomrule
\end{tabular}
\caption{\textbf{Robot results on the clips that every method produced.}}
\label{supp:tab:robot_common}
\end{table}

\begin{figure*}[t]
  \centering
  \includegraphics[width=0.9\linewidth]{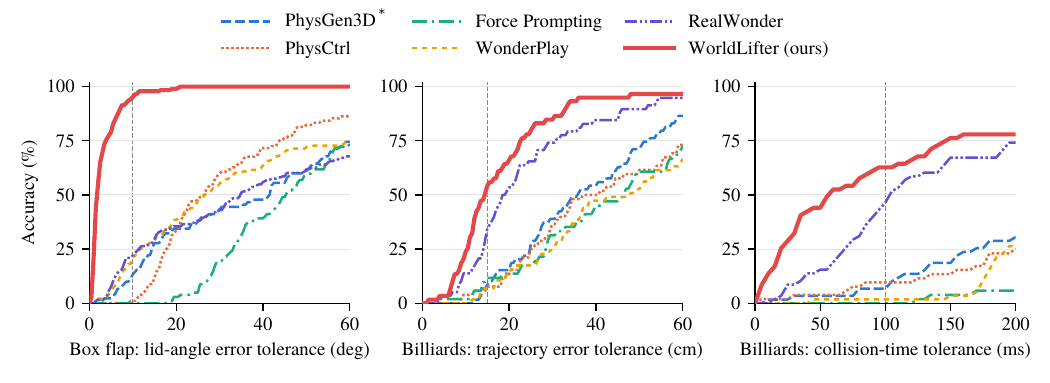}
  \caption{\textbf{Physical accuracy vs.\ tolerance.} Lid angle, ball trajectory and first-collision time. Each method is scored on the
  clips it produced; clips without a measurable result count as failures.}
  \label{supp:fig:phys_curves}
\end{figure*}

\paragraph{Physical interaction.}
\method{} is the most accurate method across tolerances (\cref{supp:fig:phys_curves}). \cref{supp:tab:phys_common} repeats \cref{tab:physics_video} on the clips that every method
produced, and \cref{supp:tab:phys_err} gives the mean errors.

\begin{table}[!htb]\centering\footnotesize
\setlength{\tabcolsep}{3pt}
\begin{tabular}{lcccc}
\toprule
 & \multicolumn{2}{c}{Box flap} & \multicolumn{2}{c}{Billiards} \\
\cmidrule(lr){2-3}\cmidrule(lr){4-5}
Method & Angle acc.$\uparrow$ & Dir.\ acc.$\uparrow$ & Traj.\ acc.$\uparrow$ & Coll.\ acc.$\uparrow$ \\
\midrule
PhysGen3D$^*$ & 10.9 & 50.0 & 10.4 & 8.3 \\
PhysCtrl & 2.2 & \textbf{100.0} & 8.3 & 8.3 \\
Force Prompting & 0.0 & 2.2 & 12.5 & 0.0 \\
WonderPlay & 30.4 & 82.6 & 6.2 & 2.1 \\
RealWonder & 30.4 & 63.0 & 35.4 & 41.7 \\
\midrule
\method{} & \textbf{100.0} & \textbf{100.0} & \textbf{52.1} & \textbf{66.7} \\
\bottomrule
\end{tabular}
\caption{\textbf{\Cref{tab:physics_video} on common clips.} Box flap 46, billiards 48 clips; same thresholds.}
\label{supp:tab:phys_common}
\end{table}

\begin{table}[!htb]\centering\footnotesize
\setlength{\tabcolsep}{3pt}
\begin{tabular}{lccc}
\toprule
 & Box flap & \multicolumn{2}{c}{Billiards} \\ \cmidrule(lr){2-2}\cmidrule(lr){3-4}
Method & Angle ($^\circ$)$\downarrow$ & Traj.\ (cm)$\downarrow$ & Coll.\ (ms)$\downarrow$ \\
\midrule
PhysGen3D$^*$ & 49.9 & 40.3 & 292 \\
PhysCtrl & 34.4 & 44.8 & 584 \\
Force Prompting & 54.8 & 47.3 & 343 \\
WonderPlay & 40.3 & 54.3 & 271 \\
RealWonder & 43.7 & 29.6 & 146 \\
\midrule
\method{} & \textbf{3.1} & \textbf{18.7} & \textbf{64} \\
\bottomrule
\end{tabular}
\caption{\textbf{Mean errors.} Over scorable clips; collision time only over clips with a detected collision.}
\label{supp:tab:phys_err}
\end{table}

\paragraph{Ablation protocol.}
The ablations in the main paper are run at inference time: one component is switched off, all other inputs and the sampling
settings stay the same, and the change is measured only on clips where the component is active; \cref{supp:tab:ablation} lists these clips.

\begin{table}[!htb]\centering\footnotesize
\setlength{\tabcolsep}{3pt}
\begin{tabular}{llrrr}
\toprule
Removed component & Evaluation clips & $n$ & PSNR$\uparrow$ & LPIPS$\downarrow$ \\
\midrule
3D anchor            & sim, moving camera & 12 & $-$2.7\%  & $+$12.4\% \\
Scene memory         & sim, occlusions & 36 & $-$8.5\%  & $+$28.9\% \\
Cross-view attention & DROID novel views            & 12 & $-$7.0\%  & $+$5.8\%  \\
Geometry denoising   & robot, same view       & 28 & $-$6.0\%  & $+$15.7\% \\
\bottomrule
\end{tabular}
\caption{\textbf{Ablation clips for \cref{tab:ablation}.} Relative change of the mean. Occlusions: scenes in which objects are occluded and reappear.}
\label{supp:tab:ablation}
\end{table}

\begin{figure*}[t]
  \centering
  \includegraphics[width=\linewidth]{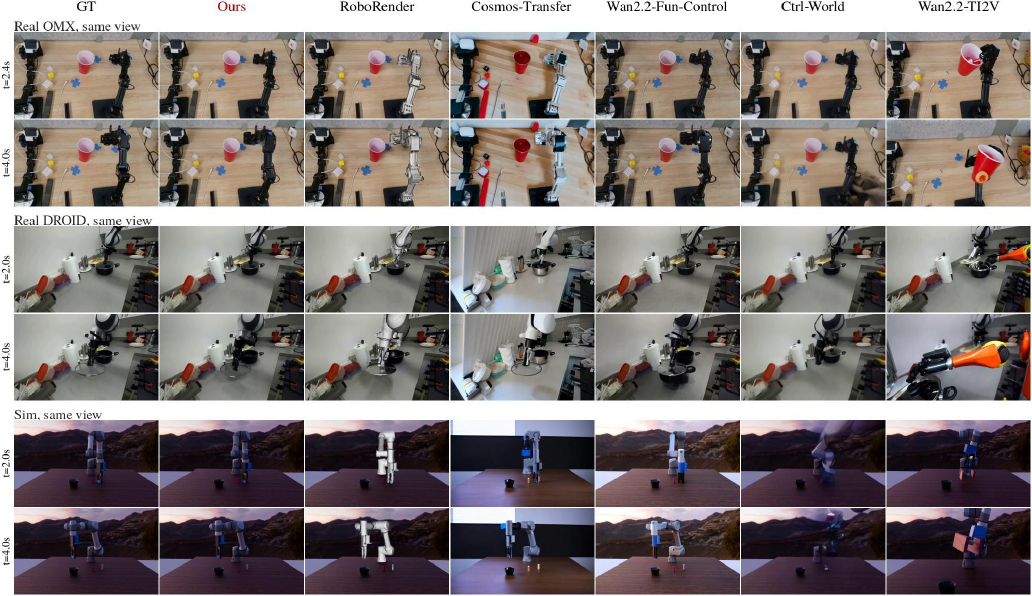}
  \caption{\textbf{Robot video generation, all methods on the same clips.} A real OMX recording, a real DROID episode and a
  simulated scene (same view), with frames at the same timestamps.}
  \label{supp:fig:cmp_robot}
\end{figure*}

\begin{figure*}[t]
  \centering
  \includegraphics[width=\linewidth]{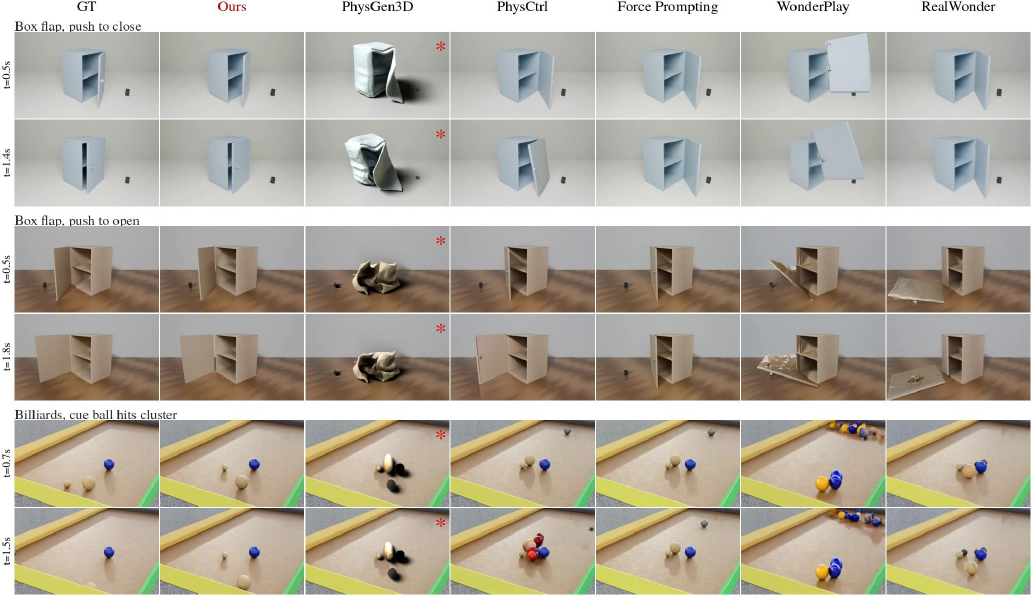}
  \caption{\textbf{Physical interaction, all methods on the same clips.} Cabinet doors pushed closed and open, and a cue ball hitting a
  cluster. The PhysGen3D column (red asterisk) is PhysGen3D$^*$.}
  \label{supp:fig:cmp_phys}
\end{figure*}

\begin{figure*}[t]
  \centering
  \includegraphics[width=0.88\linewidth]{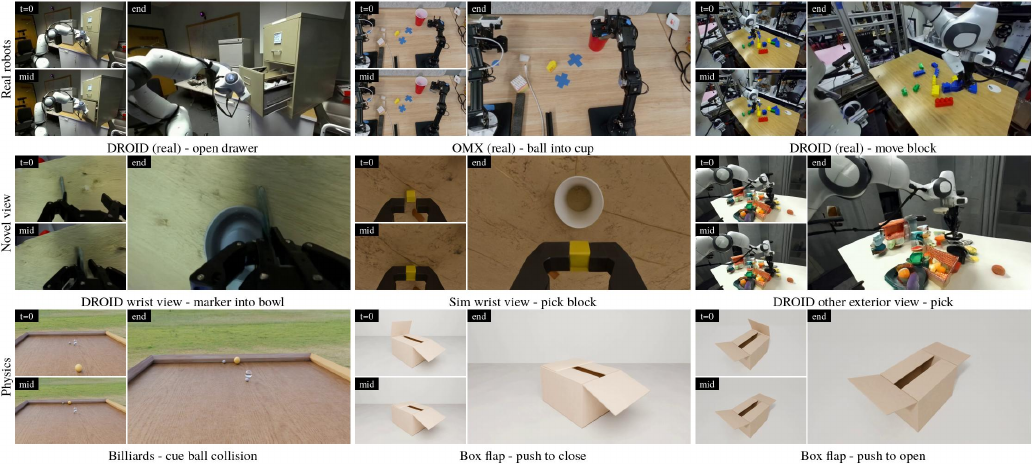}
  \caption{\textbf{\method{} on the benchmark.} Real robots (same view), novel views without a target-view frame (wrist cameras and
  the other exterior camera), and physical interaction. Each cell shows the first, middle and last generated frame.}
  \label{supp:fig:show3}
\end{figure*}

\paragraph{Qualitative comparison.}
\cref{supp:fig:cmp_robot,supp:fig:cmp_phys} compare all methods on the same clips, and \cref{supp:fig:show3} shows more \method{}
results from the benchmark.

\section{Policy Learning}
\label{supp:policy}
\paragraph{Data.}
Each workspace is lifted from one photo (\cref{supp:recon}). A scripted expert in MuJoCo produces demonstrations, and only
successful ones are kept. Object positions are sampled around their positions in the photo, and first frames for new layouts are
made by editing the photo with an image-editing model so that the objects match the simulated layout. For each setting, one policy
is trained on MuJoCo renderings and one is trained or tuned on photorealistic observations generated by \method{}. No real demonstrations are used.

\begin{figure*}[t]
  \centering
  \includegraphics[width=\linewidth]{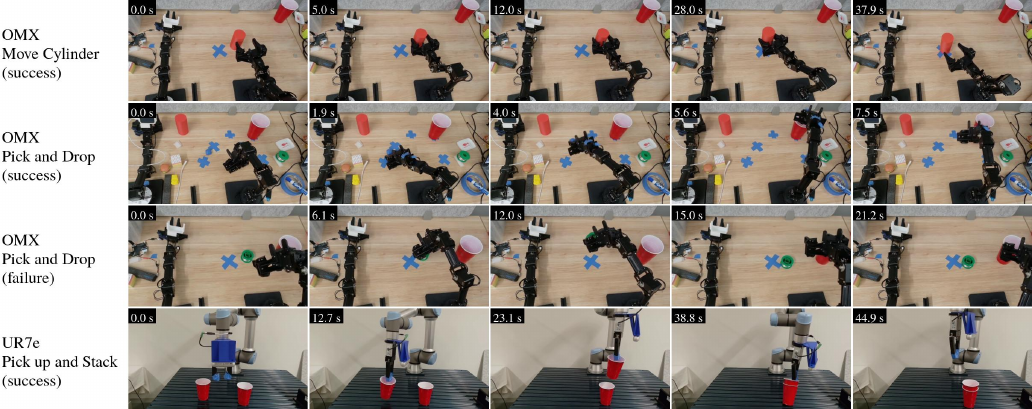}
  \caption{\textbf{Real-robot policy rollouts.} Each row ends at the release (time in seconds). OMX: Move Cylinder (onto the X) and
  Pick and Drop (into the cup); UR7e: Pick up and Stack. Third row, failure: the tape roll slips out of the gripper while it is carried,
  and the arm reaches the cup without it.}
  \label{supp:fig:real_roll}
\end{figure*}

\paragraph{Policy and evaluation.}
We use Diffusion Policy (LeRobot implementation) with a ResNet-18 encoder initialized from ImageNet. It observes the camera images and the joint state, and predicts absolute joint targets and the gripper command in chunks of 16.
Each of the five settings is tested with 50 trials in MuJoCo and 50 on the real robot (\cref{tab:sim2real_results}). On the real robots the arm returns to the training rest pose before every trial, and the objects are placed
inside the training region but not at fixed positions. Success follows the simulator success test of each task (\eg, a stacked cup
must stay upright on the lower cup after release). The UR7e uses an external camera, the OMX a fixed top-down camera, and the
SO-101 an external and a wrist camera (\cref{fig:robot_setup,fig:failure_comparison}). For SO-101 we also train with observations from Isaac Sim, Cosmos-Transfer and RoboRender.
\cref{supp:fig:real_roll} shows real-robot episodes, including a failure.

The table compares Diffusion Policy (DP), $\pi_{0.5}$ and MolmoAct2 on Move and Pick.
Training with \method{} observations improves real-robot success over MuJoCo renderings for all three policies.

\begin{table}[!ht]\centering\footnotesize
\setlength{\tabcolsep}{3pt}
\begin{tabular}{@{}llcccc@{}}
\toprule
 & & \multicolumn{2}{c}{Move} & \multicolumn{2}{c}{Pick} \\
\cmidrule(lr){3-4}\cmidrule(lr){5-6}
Model & Training data & MuJoCo & Real & MuJoCo & Real \\
\midrule
DP & MuJoCo    & 49 &  9 & 50 &  0 \\
   & \method{} & 49 & 41 & 50 & 36 \\
\midrule
$\pi_{0.5}$ & none      &  0 &  0 &  0 &  0 \\
            & MuJoCo    & 42 &  4 & 38 &  1 \\
            & \method{} & 40 & 22 & 36 & 15 \\
\midrule
MolmoAct2 & none      &  0 &  0 &  0 &  0 \\
          & MuJoCo    & 37 &  3 & 32 &  0 \\
          & \method{} & 35 & 25 & 30 & 18 \\
\bottomrule
\end{tabular}
\caption{\textbf{Policy learning with different visual training data.} Successes out of 50 trials per task and test domain.
``none'' denotes zero-shot evaluation; the other settings use the same demonstrations with MuJoCo or \method{} observations.}
\label{supp:tab:vla}
\end{table}

\begin{figure*}[t]
  \centering
  \includegraphics[width=\linewidth]{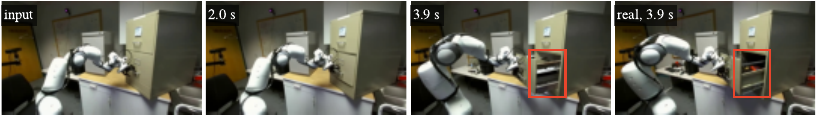}
  \caption{\textbf{Failure case.} The inside of the drawer is not visible in the input, and the generated contents (third panel) differ
  from the real ones (right).}
  \label{supp:fig:limit}
\end{figure*}

\section{Agent Improvement through\texorpdfstring{\\}{ } Visual Experience}
\label{supp:agent}
The fog world is a manipulation scene in which dense fog hides the target object from the camera. The agent is \mbox{GPT-6.1}~Sol in
the Agent as Policy (AgP) framework: it receives camera images and issues robot commands, and its parameters are never updated.
Without prior experience it completes the task only after long exploration. It then practices in \method{}-generated videos of the
foggy scene; after each episode it writes the strategies that worked as short instructions, which are added to its prompt, so the
experience is kept only as text. Over five episodes it learns to sweep the fog away with the arm before reaching for the object, and
the task completion time decreases from about 14.5 to 3.5 minutes while the number of executed commands decreases from 80 to 32
(\cref{fig:agent_learning}). The same procedure with a conventional simulation of the fog does not give a comparable improvement,
because the simulated fog does not reproduce the real visual conditions.

After each practice episode the agent rewrites its notes, at most 20 lines, from its own report, its command log and the
outcome of the episode. The notes may not contain object coordinates, because the orange and the X move in every episode, so
they can only carry strategies; they are the only experience passed to the next episode. \Cref{supp:tab:notes} lists
the rules each version added and the episode that used it, and \cref{supp:fig:fog_notes} gives the notes used in the fastest episode
verbatim.

The notes change in three ways. First, the agent fixes the order of the task: after it dropped the orange in episode~1
while searching with the orange in the gripper, the notes require it to locate both the orange and the X before grasping.
Second, it learns how to look through the fog: instead of repeating captures from the same washed-out view, it lowers the
empty gripper into the fog layer, first to 5.5--6\,cm and then to 3.5\,cm above the table, where the X becomes visible in
the wrist camera. The agent calls the fog ``fog/glare'' and never states why the low view works, but it keeps this behavior
in every later version. Third, it removes wasted steps that it reads off its own timeline: captures after refused moves,
repeated status calls, pauses between routine steps, and extra confirmation views once two views agree.

\begin{table*}[t]
  \centering
  \footnotesize
  \setlength{\tabcolsep}{4pt}
  \begin{tabular}{@{}l p{12.6cm} c@{}}
    \toprule
    Notes & Main rules added (paraphrased from the agent's notes) & Next episode \\
    \midrule
    none        & -- & 1: 14.4\,min, 80 cmds \\
    after ep.~1 & Locate both the orange and the X before grasping (searching while holding the orange caused a drop). Use the
                  external view only for coarse location and close wrist views for precise localization. If the view is unclear,
                  move the empty gripper to a different view; repeated captures from the same pose do not resolve the glare.
                & 2: 5.5\,min, 39 cmds \\
    after ep.~2 & Go directly to low wrist views (about 7.5--9\,cm above the table) instead of high oblique views. Stop searching
                  once the X is confirmed.
                & 3: 7.3\,min, 60 cmds \\
    after ep.~3 & If the X is obscured, promptly look from 5.5--6\,cm instead of extending a high sweep. Search with overlapping
                  wrist views and record the covered area. Two agreeing views suffice to confirm the X. After a refused move the
                  view is unchanged, so skip the capture.
                & 4: 6.8\,min, 60 cmds \\
    after ep.~4 & The X was revealed only at 3.5\,cm; lower sooner. Look at the orange again right before grasping, since the search
                  can nudge it. Cut 10--20\,s pauses and the captures after refused moves, but keep the grasp, lift and final checks.
                & 5: 3.5\,min, 32 cmds \\
    \bottomrule
  \end{tabular}
  \caption{\textbf{How the notes improve.} Each row is one version of the agent's notes and the episode that used it.}
  \label{supp:tab:notes}
\end{table*}

\begin{figure*}[t]
  \centering
  \fbox{\begin{minipage}{0.97\linewidth}
  \scriptsize\ttfamily
  1. Read status/state and take one initial external+wrist capture; home only if needed. Locate both orange and X before grasping.\\
  2. Fixed external view has strong fog/glare and can crop the final orange; use it for coarse location, then refine with wrist views.\\
  3. Open fully before approach: 62{\textdegree} gives about 91 mm jaw gap. Record the orange's coarse position and keep low searches clear of it.\\
  4. Search overlapping wrist footprints systematically, recording coverage; do not revisit washed-out views without changing height or viewpoint.\\
  5. Begin near z=0.075-0.09 m, tilt=0-15{\textdegree}, yaw=0; if the X is obscured, promptly inspect at z=0.055-0.06 m instead of extending a high sweep.\\
  6. This attempt needed z=0.035 m, tilt=10{\textdegree}, yaw=0 to reveal the X. Use this locally over clear table, with clearance checked; raise before crossing near the orange. Contrast enhancement can help.\\
  7. Empty-gripper yaw changes can improve visibility but may fail IK; prioritize height/viewpoint changes. Never rotate widely while holding fruit.\\
  8. Keep translations within about 0.20 m; split longer moves after TOO\_FAR. Refused moves leave the view unchanged: skip the redundant capture.\\
  9. After IK\_FAILED, try mode="plan" once, then change position/height/tilt. It rescued a prior pose but both identical retries failed this attempt; tilt=20{\textdegree} helped one alternative.\\
  10. Deproject actual visible centres using the exact capture ID and camera: plane\_z=0 for X, $\approx$0.03 m for orange. Never measure a blank image centre.\\
  11. Confirm X from one nearby distinct wrist view, save its table position, and stop searching; two agreeing views suffice without external confirmation.\\
  12. Re-perceive the orange immediately before grasping: its position changed during this search, possibly from a nudge. Do not trust the initial estimate.\\
  13. Align above its fresh centre at z$\approx$0.09 m, tilt=0, yaw=0; set orientation there, then descend vertically to z$\approx$0.033 m with jaws fully open.\\
  14. Combined low rotation/descent previously caused SETTLE\_MISS. Inspect achieved pose; raise and realign if needed, never force downward.\\
  15. Close until contact; successful gaps span roughly 57.8-64 mm. Check alignment, lift vertically from achieved grasp position to z$\approx$0.085 m, and capture once to verify retention.\\
  16. Carry directly to saved X at z$\approx$0.085 m with unchanged yaw; tilt=0-15{\textdegree} worked. Complete all searching before pickup.\\
  17. Lower over X through z$\approx$0.06 m, set tilt=0 there if needed, then descend vertically to z$\approx$0.039 m; check achieved height without pressing fruit into table.\\
  18. Open fully, withdraw vertically to z$\approx$0.065-0.085 m, and capture: orange must remain on table beneath clear open jaws. Compare its centre at plane\_z$\approx$0.03 m with saved X, which fruit may conceal.\\
  19. Stop after release, withdrawal and placement verification within 3.5 cm tolerance. Skip routine transit frames, redundant status, and home/external confirmation when wrist evidence suffices.\\
  20. Attempt 4: referee success, 0.5 cm error, 6.8 min, 60 commands. X search/confirmation took $\approx$3.5 min; lower sooner, omit the two captures after refused moves, and cut 10-20 s pauses while preserving grasp/lift/final checks.
  \end{minipage}}
  \caption{\textbf{Notes written by the agent after practice episode 4}, verbatim; they are the only experience carried into
  episode 5.}
  \label{supp:fig:fog_notes}
\end{figure*}

\section{Limitations}
\label{supp:limit}
Lifting is selective, so objects that are not in the input image, such as the contents of a closed drawer, are not reconstructed
(\cref{supp:fig:limit}). Regions never seen in the input are filled in by the video model, and under a large camera motion the far
background can change. The physics is only as good as the simulator and its parameters, which are set per
object category. Future work includes reconstructing more of the scene and using more accurate simulators.

\section{More Qualitative Results}
\label{supp:qual}
\begin{figure*}[t]
  \centering
  \includegraphics[width=\linewidth]{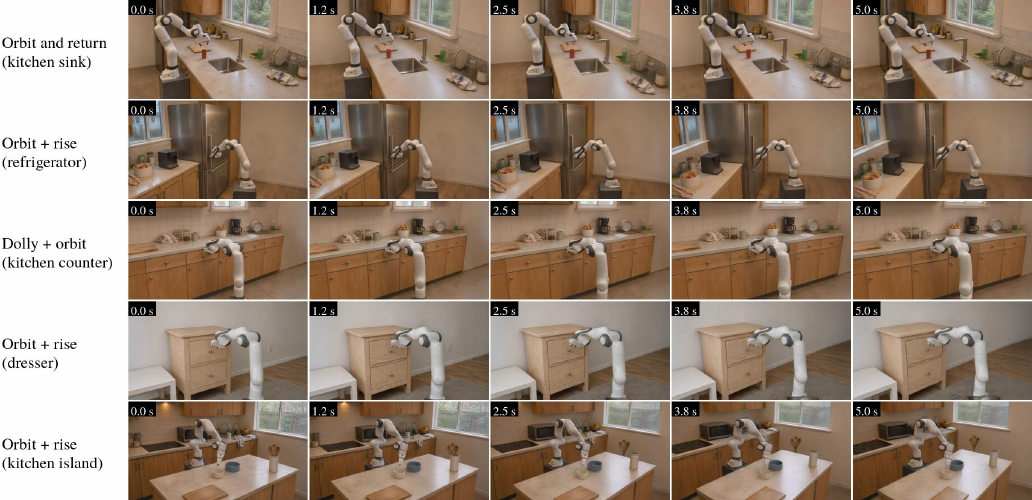}
  \caption{\textbf{Moving cameras.} An orbit that returns to the input view, orbits
  with rise in front of a refrigerator, a dresser and a kitchen island, and a dolly with orbit along a kitchen counter. Timestamps top-left.}
  \label{supp:fig:cams}
\end{figure*}

\begin{figure*}[t]
  \centering
  \includegraphics[width=\linewidth]{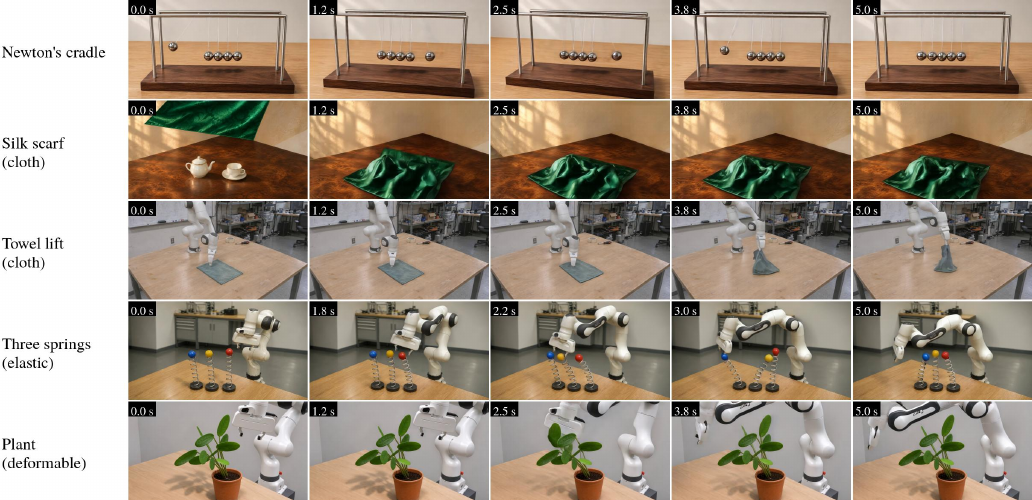}
  \caption{\textbf{Physical phenomena.} A Newton's cradle and a silk scarf draping over a teapot and a cup, under a slowly orbiting
  camera; a towel lifted by a gripper, and three springs and plant leaves swept by a robot arm.}
  \label{supp:fig:phys_strips}
\end{figure*}

\begin{figure*}[t]
  \centering
  \includegraphics[width=0.8\linewidth]{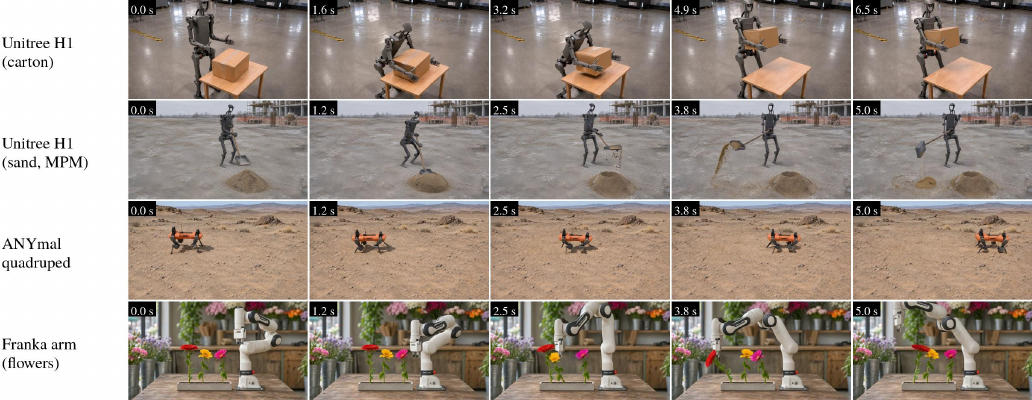}
  \caption{\textbf{Embodiments.} A Unitree H1 humanoid lifting a carton and digging sand, an ANYmal quadruped, and a Franka arm
  pushing flowers.}
  \label{supp:fig:emb}
\end{figure*}

\begin{figure*}[t]
  \centering
  \includegraphics[width=0.8\linewidth]{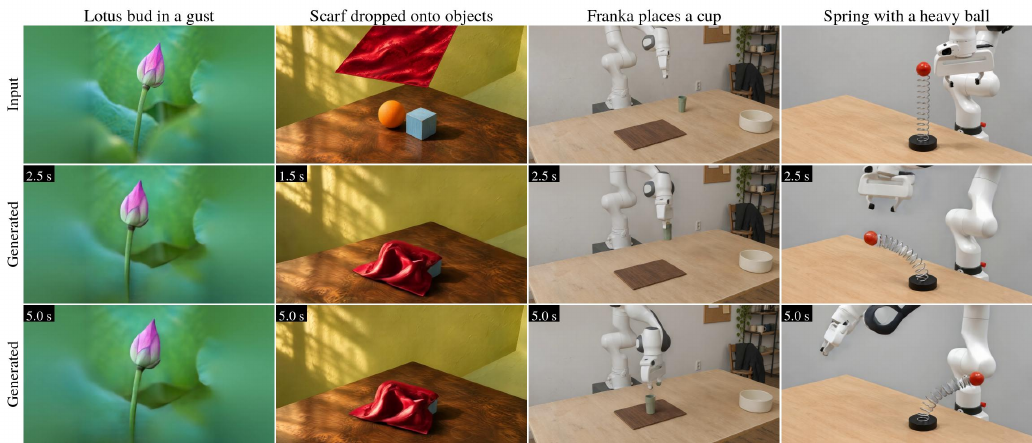}\\[4pt]
  \includegraphics[width=0.8\linewidth]{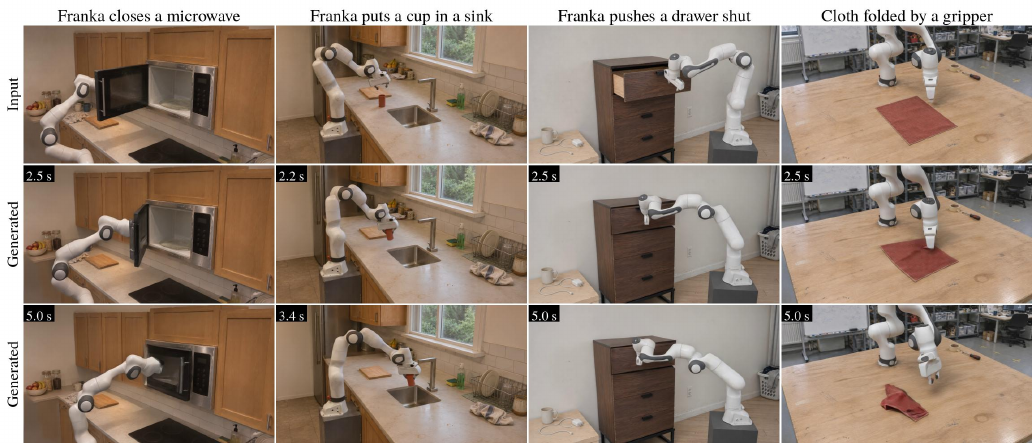}
  \caption{\textbf{More scenes.} In each block the top row is the input image and the rows below are generated frames (time in seconds).
  Upper block: a lotus bud bent by a gust and a silk scarf dropped onto a ball and a block (slowly moving camera), a Franka placing a cup,
  and a spring with a heavy ball knocked by a robot arm. Lower block: closing a microwave, putting a cup in a sink, pushing a drawer shut,
  and folding a cloth.}
  \label{supp:fig:qual}
\end{figure*}

\cref{supp:fig:cams,supp:fig:phys_strips,supp:fig:emb,supp:fig:qual} show more results generated from a single image and a
simulated rollout: moving cameras, physical phenomena, other embodiments and further scenes. The clips use the simulators of \cref{supp:tab:sim}, MuJoCo joint springs for the
springs, and an elastic rod with air drag for the lotus stem.

\end{document}